%% file: main.tex
\documentclass[11pt,a4paper]{article}
\usepackage{simate}
\input{preamble}

\input{metadata}
\hypersetup{pdftitle={\PaperTitle},pdfauthor={\PaperAuthors}}

\begin{document}
\etocdepthtag.toc{main}
\MakeSimateTitle
\suppressfloats[t]
\input{section/teaser_figure}
\input{section/introduction}
\input{section/related}

\input{section/method}

\input{section/experiments}
\FloatBarrier
\input{section/conclusion}

\section*{LLM Usage Statement}
We used gpt6astra to assist with drafting and editing the manuscript, preparing figure and table layouts, checking references, and developing and reviewing analysis and evaluation scripts. We also tested ChatGPT for fine-grained physical evaluation (Section~\ref{sec:discussion}). We reviewed all AI-assisted material and take full responsibility for the paper's content.

\bibliographystyle{plainnat}
\bibliography{main}

\clearpage
\pagenumbering{arabic}
\renewcommand{\thepage}{S\arabic{page}}
\begin{center}
{\SimateTitleFont\Large \PaperTitle\par}
\smallskip
{\SimateHeadingTypeface\large Supplementary Material\par}
\end{center}
\appendix
\etocdepthtag.toc{appendix}
\input{appendix/contents}
\input{appendix/appendix_dataset}
\FloatBarrier
\input{appendix/appendix_processing}
\FloatBarrier
\input{appendix/appendix_training}
\FloatBarrier
\Needspace{6\baselineskip}
\input{appendix/appendix_evaluation}

\FloatBarrier
\input{appendix/appendix_results}
\FloatBarrier
\input{appendix/appendix_policy}
\end{document}

%% file: preamble.tex
\usepackage{adjustbox}
\usepackage{etoc}
\usepackage{enumitem}
\usepackage{tabularx,array,colortbl,multirow}
\usepackage{longtable}
\usepackage{placeins,needspace}
\usepackage{float}
\input{math_commands}

\definecolor{myPurple}{rgb}{0.4, .0, .8}
\definecolor{myGreen}{rgb}{0, .8, .3}
\definecolor{myRed}{rgb}{0.8, .2, .2}
\definecolor{myOrange}{rgb}{0.8, 0.45, 0.0}
\definecolor{myBlue}{rgb}{.0, .0, 1.0}
\definecolor{myCyan}{rgb}{0.00, 0.60, 0.70}
\definecolor{myMagenta}{rgb}{0.80, 0.10, 0.60}
\definecolor{myTeal}{rgb}{0.00, 0.50, 0.45}
\definecolor{myBrown}{rgb}{0.60, 0.30, 0.10}
\definecolor{myPink}{rgb}{0.90, 0.20, 0.45}
\definecolor{myOlive}{rgb}{0.50, 0.55, 0.00}
\definecolor{myIndigo}{rgb}{0.30, 0.20, 0.70}
\definecolor{myCoral}{rgb}{0.90, 0.30, 0.25}
\definecolor{myViolet}{rgb}{0.60, 0.20, 0.80}
\definecolor{myDarkGreen}{rgb}{0.10, 0.50, 0.15}
\definecolor{myNavy}{rgb}{0.10, 0.30, 0.60}

%% file: math_commands.tex
\usepackage{amsmath,amsfonts,bm}

\def\eqref#1{equation~\ref{#1}}

\def\1{\bm{1}}

\DeclareMathAlphabet{\mathsfit}{\encodingdefault}{\sfdefault}{m}{sl}
\SetMathAlphabet{\mathsfit}{bold}{\encodingdefault}{\sfdefault}{bx}{n}



%% file: metadata.tex
\newcommand{\PaperTitle}{RoboWorld100: Learning and Evaluating \mbox{Robot World Models from Diverse Play}}
\newcommand{\CorrespondingAuthorMark}{%
  \tikz[x=1em,y=1em,baseline=0pt,line width=.075em,line join=round,line cap=round]{%
    \draw[rounded corners=.09em] (0,0) rectangle (1.04,.70);
    \draw (.06,.63) -- (.52,.31) -- (.98,.63);}}
\newcommand{\PaperAuthor}[2]{\texorpdfstring{\mbox{#1\textsuperscript{\normalfont #2}}}{#1}}
\newcommand{\PaperAuthors}{%
  \PaperAuthor{Haowen Gong}{1,2*}, \PaperAuthor{Qiming Qiu}{1,3*},
  \PaperAuthor{Mazeyu Ji}{1*\textdagger}, \PaperAuthor{Zhongyuan Bao}{3}, \PaperAuthor{Zijian Wu}{1,4}%
  \texorpdfstring{\\[5pt]}{, }%
  \PaperAuthor{Kaiyan Xiao}{1,5}, \PaperAuthor{Zhe Cheng}{1,5},
  \PaperAuthor{Shengzhe Gan}{1,6}, \PaperAuthor{Xinglei Yu}{1,3},
  \PaperAuthor{Fangneng Zhan}{1,7\,\CorrespondingAuthorMark}}
\newcommand{\PaperAffiliations}{%
  \textsuperscript{1}Simate \enspace \textsuperscript{2}Shanghai Jiao Tong University \enspace
  \textsuperscript{3}Fudan University \enspace \textsuperscript{4}Nanjing University \enspace
  \textsuperscript{5}Tongji University\\[4pt]
  \textsuperscript{6}Southern University of Science and Technology \enspace
  \textsuperscript{7}The Hong Kong University of Science and Technology}
\newcommand{\PaperAuthorNotes}{%
  \textsuperscript{*}Equal contribution. \quad
  \textsuperscript{\textdagger}Project lead. \quad
  \textsuperscript{\CorrespondingAuthorMark}\,Corresponding author.}
\newcommand{\PaperEmail}{}
\newcommand{\PaperCode}{}
\newcommand{\PaperProjectPage}{https://boardersmoved.github.io/roboworld100-page/}
\newcommand{\PaperAbstract}{\input{section/abstract}}

%% file: section/abstract.tex


Action-conditioned world models promise learned simulators for robot policy evaluation and reinforcement learning, but must capture physical interactions beyond the execution patterns of individual tasks. \textbf{Task-relevant play} broadens interaction coverage beyond prescribed solutions, yet existing play datasets remain limited in task, robot platform, and observation diversity. We introduce \textbf{RoboWorld100}, a framework and benchmark integrating human-play data collection with world-model training and evaluation. It covers ten categories of manipulation and physical interaction and over 100 task–platform settings across real and simulated environments, spanning diverse robots, collection schemes, and camera configurations. Beyond visual quality, our evaluation measures \textbf{action consistency} and \textbf{task-progress consistency} to assess whether predictions faithfully reflect supplied actions and execution outcomes. Closed-loop policy evaluation and in-model reinforcement learning further examine whether learned dynamics support policy optimization and whether improvements transfer to real robots.

%% file: section/teaser_figure.tex
\begin{figure}[t]
    \centering
    \includegraphics[width=0.95\linewidth,trim=0bp 72bp 0bp 32bp,clip]{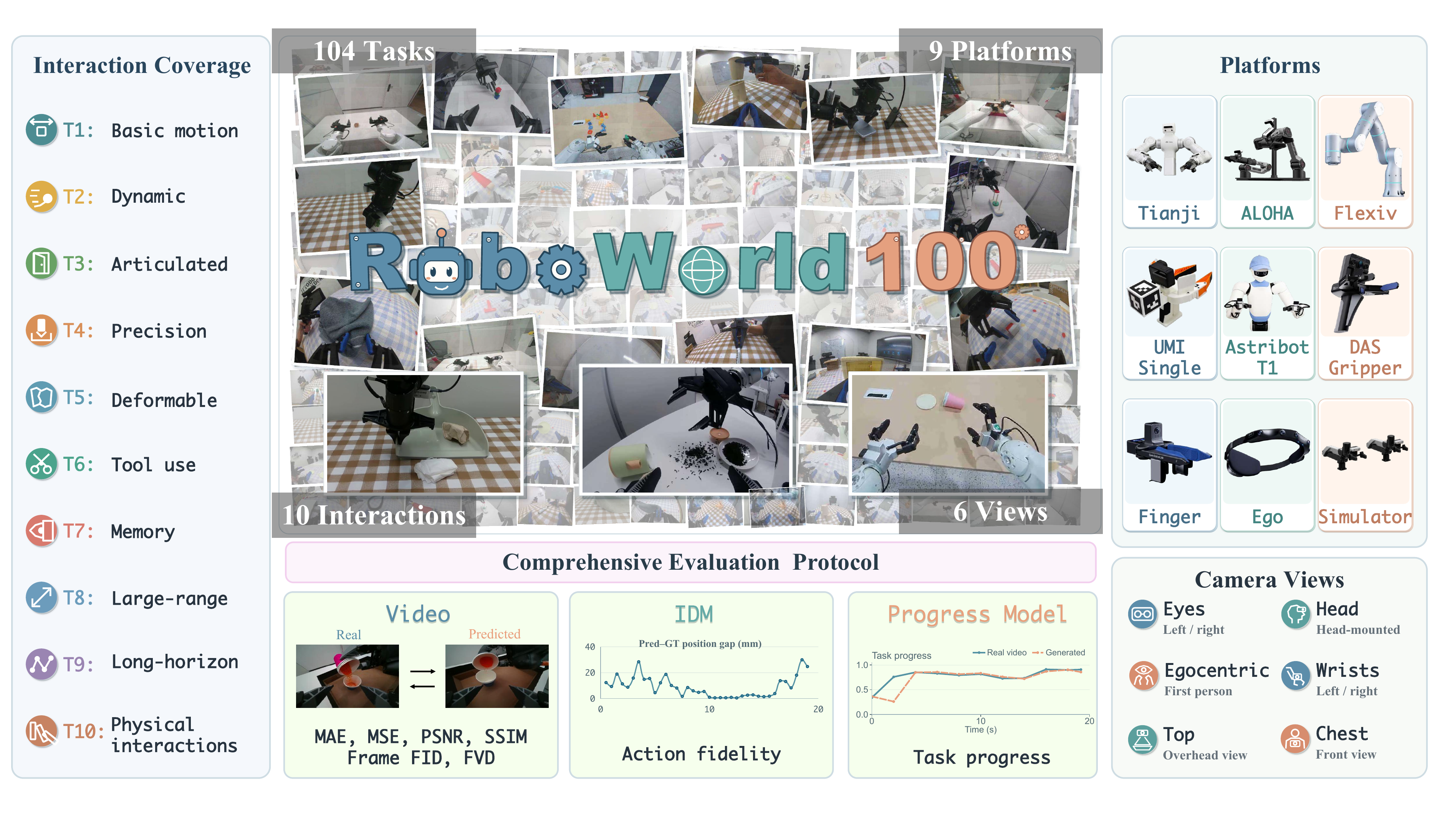}
    \caption{\textbf{RoboWorld100 Overview.} A framework integrating task-relevant human-play collection with robot world-model training and evaluation, assessing visual quality, action consistency, and task-progress consistency.}
    \label{fig:teaser}
\end{figure}

%% file: section/introduction.tex
\section{Introduction}

Action-conditioned world models must reliably predict the consequences of robot actions to serve as simulators for policy evaluation and learning. A central obstacle is interaction coverage: demonstrations and task-driven policy rollouts concentrate on behaviors used to execute particular tasks, leaving other relevant action--outcome relationships sparsely observed~\citep{guo2026vlaw,yin2026playworld}. Additional failures and recoveries do not, by themselves, resolve this limitation. For example, repeated attempts by a pick-and-place policy need not systematically cover pushing the same objects. Reliable simulation calls for exploration beyond a task's usual execution patterns.

We focus on \emph{task-relevant play}: human-guided exploration of meaningful interactions within a task environment, with freedom to vary and combine actions beyond a prescribed solution. Operators use their knowledge of objects and interaction goals to select informative behaviors without requiring a trained collection policy for each setting. Failures, recoveries, and alternative strategies arise within this broader exploration. Prior work demonstrates the value of play for robot learning and world-model adaptation~\citep{lynch2020play,chandra2025diwa,yin2026playworld}; extending its coverage across embodiments, interaction requirements, and observations remains an important data-design challenge.

Evaluation presents a second obstacle: visual resemblance alone does not establish faithful action consequences. Image and video similarity can overlook errors in motion or task progression~\citep{ge2024fvdbias,li2025worldmodelbench}. Recent evaluations consequently examine physical reliability and functional utility~\citep{shang2026worldarena,jiang2026robowmbench}. Across diverse interaction environments, evaluation should also localize model weaknesses and test whether predictive accuracy supports policy assessment and learning.

We introduce \textbf{RoboWorld100} (Figure~\ref{fig:teaser}), a dataset and evaluation framework spanning 104 task--platform settings, ten interaction categories, nine collection platforms, and six camera-view types. It is the first task-relevant human-play dataset that combines real and simulated interactions to support systematic adaptation and evaluation of action-conditioned world models across diverse embodiments, interaction categories, and camera configurations. We organize this coverage into \emph{micro-worlds}, each defined by its embodiment, observation--action interface, and scene and object configurations. Their requirements range from basic manipulation to precision, deformation, memory, and long-horizon interaction. With reliable general-purpose simulation still an open goal, these bounded environments provide a measurable route forward: adapt pretrained models, identify their limits, and progressively address broader and more demanding interactions.

Our evaluation combines visual quality with action consistency and task-progress consistency, and tracks their evolution during continuous rollouts to assess long-horizon stability. The interaction taxonomy supports tracing prediction errors to specific settings. Experiments show that task-relevant play improves prediction quality and reveal model weaknesses that visual metrics alone can miss. Closed-loop policy evaluation and in-model reinforcement learning further support the use of learned simulators for policy assessment and improvement, with gains transferring to real robots in the tested settings.

Our contributions are summarized below.
\begin{itemize}[leftmargin=1.2em,itemsep=2pt,topsep=2pt]
    \item A task-relevant human-play dataset covering 104 task–platform settings, organized by interaction requirements to support world-model adaptation across diverse embodiments and observations.
    \item A paired evaluation protocol that measures visual quality, action consistency, and task-progress consistency, and tracks their evolution during continuous rollouts to assess long-horizon stability.
    \item Empirical evidence for the value of play under matched training budgets, together with evaluations of learned simulators for policy assessment and reinforcement learning with real-robot transfer.
\end{itemize}

%% file: section/related.tex
\section{Related Work}

\paragraph{Action-Conditioned World Models}

Action-conditioned world models are forward dynamics models that predict future states from observation histories and control inputs~\citep{ai2025dynamicsreview}. Prior work has learned the consequences of actions in visual-feature and pixel spaces to support planning and control~\citep{ebert2018visualforesight,zhou2024dinowm,assran2025vjepa2}. As data volumes and model performance have increased, their applications have expanded from prediction and planning to policy evaluation~\citep{gigaworld2026gigaworld1,li2025worldeval,tseng2025scalableevaluation,jeon2026roboworld}, the generation of policy training data~\citep{guo2026vlaw}, and reinforcement learning of policies within world models to reduce the high cost of real-robot interaction~\citep{jiang2025world4rl,zhu2025wmpo,sharma2026worldgymnast,qiu2026gesim2}. However, action-conditioned world models trained on data with narrow coverage are prone to out-of-distribution prediction errors. These errors may be exploited during policy optimization, preventing improvements within the model from translating into real-world gains~\citep{yin2026playworld}. Supplementing the data with failure cases and contact interactions has been shown to be an important means of correcting such prediction biases~\citep{guo2026vlaw,yin2026playworld}. RoboWorld100 supports the adaptation of existing models to diverse interaction environments and examines both their predictive consistency and their utility for policy optimization.
\paragraph{Evaluation Frameworks for World Models}

Some video prediction evaluations primarily focus on the visual quality of generated observations and their similarity to real data~\citep{yan2021videogpt,voleti2022mcvd,gao2022simvp}. Recently, evaluation has expanded to dimensions such as motion consistency, physical commonsense, and task semantics~\citep{huang2024vbench,bansal2024videophy,li2025worldmodelbench,yue2025ewmbench}. Studies also assess the functional utility of world models through planning, policy evaluation, and learning within the model~\citep{qin2025worldsimbench,zhang2026worldinworld,fan2026wowworldeval,shang2026worldarena,shang2026worldarena2}, or further examine action following, physical reliability, and behavioral executability~\citep{yang2026mirabench,chen2026worldecho,jiang2026robowmbench,liu2026kinebench}. Building on this broader view of evaluation, RoboWorld100 compares generated and reference executions through visual quality, action consistency, and task-progress consistency, and connects these measurements to downstream simulator applications.

\paragraph{Enhancing World Model Performance with Play Data}

Play broadens the data distribution through unstructured exploration and has been used to improve policy performance~\citep{lynch2020play,lynch2021languageconditioned,cui2022playtopolicy,chen2023playfusion,rosetebeas2023tacorl,mees2022calvin} and train world models~\citep{sekar2020plan2explore,nematollahi2025lumos,chandra2025diwa}. However, existing work on play data remains limited in collection scope and scalability. Autonomous data collection relies on existing policies and their corresponding execution interfaces, with interaction coverage constrained by the capabilities of the data collection policy~\citep{zhou2024soar,yin2026playworld}. Studies using human play for world models have primarily been validated on specific robots and in particular manipulation environments, with a focus on skill learning and policy adaptation~\citep{nematollahi2025lumos,chandra2025diwa}. In contrast, we establish a diverse human play data collection framework, broadening the coverage of complex physical interactions to provide a more substantial data foundation for improving the dynamics prediction accuracy of world models.
Table~\ref{tab:data_comparison} compares the collection scope of RoboWorld100 with that of existing robot manipulation datasets.

\input{section/data_comparison}

%% file: section/data_comparison.tex
\begin{table}[!t]
\centering
\captionsetup{position=top,skip=4pt}
\caption{Comparison of robot manipulation datasets.}
\label{tab:data_comparison}
\footnotesize
\color{black}
\setlength{\tabcolsep}{2.5pt}
\renewcommand{\arraystretch}{1.10}
\begin{tabularx}{\linewidth}{@{}>{\raggedright\arraybackslash}X c c c c c l@{}}
\toprule[0.8pt]
\textbf{Dataset} & \textbf{Play} & \textbf{Embodiments} & \textbf{Tasks} & \textbf{Trajectories} & \textbf{Domain} & \textbf{Collection Method} \\
\midrule[0.4pt]
DROID \citep{khazatsky2024droid} & $\times$ & 1 & 86 & 76k & Real & Human Teleoperation \\
BridgeData V2 \citep{walke2023bridgedata} & $\times$ & 1 & N/A & 60.096k & Real & Human+auto \\
RoboMIND \citep{wu2025robomind} & $\times$ & 4 & 479 & 112k & Real+Sim & Human Teleoperation \\
RoboCOIN \citep{wu2025robocoin} & $\times$ & 15 & 421 & 180k+ & Real & Human Teleoperation \\
AGIBOT WORLD 2026 & $\checkmark$ & 1 & 10\textsuperscript{\dag} & N/A & Real & Human Teleoperation \\
CMU PlayFusion \citep{chen2023playfusion} & $\checkmark$ & 1 & N/A & 0.576k & Real & Human Teleoperation \\
DiWA \citep{chandra2025diwa} & $\checkmark$ & 1 & 3 & 1.496k & Real & Human Teleoperation \\
PlayWorld \citep{yin2026playworld} & $\checkmark$ & 1 & N/A & 6.868k\textsuperscript{*} & Real & Autonomous \\
\rowcolor[HTML]{E8F3E6}
\textbf{RoboWorld100 (Ours)} & $\bm{\checkmark}$ & \textbf{9} & \textbf{104} & \textbf{13k} & \textbf{Real+Sim} & \textbf{Human collection} \\
\bottomrule[0.8pt]
\end{tabularx}
\par\smallskip
\raggedright
\textsuperscript{\dag}The AGIBOT row covers the \href{https://huggingface.co/datasets/agibot-world/AgiBotWorld2026}{Rich Interaction subset}: 10 distinct released task IDs; its total trajectory count remains unverified.
DiWA includes 3 released task labels and 1,496 episodes (1,252 train + 244 validation).
\textsuperscript{*}PlayWorld reports 6,868 episodes in the public preview (6,182 train + 686 validation). CMU PlayFusion uses the public TFDS release (576 episodes).
\par
\end{table}

%% file: section/method.tex
\section{Method}
\label{sec:method}

\subsection{Data Collection, Processing, and Training}
\label{sec:data_pipeline}

Figure~\ref{fig:pipeline} summarizes data collection, world-model generation and evaluation, and simulator applications.

\Needspace{8\baselineskip}
\input{section/data_collect}
\input{section/pipeline_figure}
\input{section/model_training}

\input{section/evaluation}
\input{section/applications}

%% file: section/data_collect.tex
\paragraph{Data collection.}
\label{sec:data_collection}
We design micro-worlds in real and simulated environments around ten interaction categories (Appendix~\ref{app:dataset_catalog}), selecting objects and scene configurations that expose the corresponding interaction challenges. Operators collect task-relevant play through teleoperation, handheld devices, or direct hand interaction. They use knowledge of the task and objects to choose, repeat, and combine actions that explore interactions around the task objective, adapting their choices to the observed object state and preceding interaction. We record approximately 20-second training episodes, retaining successful manipulations, failures, ineffective actions, and recovery with their subsequent effects. Evaluation includes successful and failed executions, with a separate long-rollout subset of approximately one-minute episodes.

%% file: section/pipeline_figure.tex
\begin{figure}[!htb]
    \centering
    \includegraphics[width=0.94\linewidth]{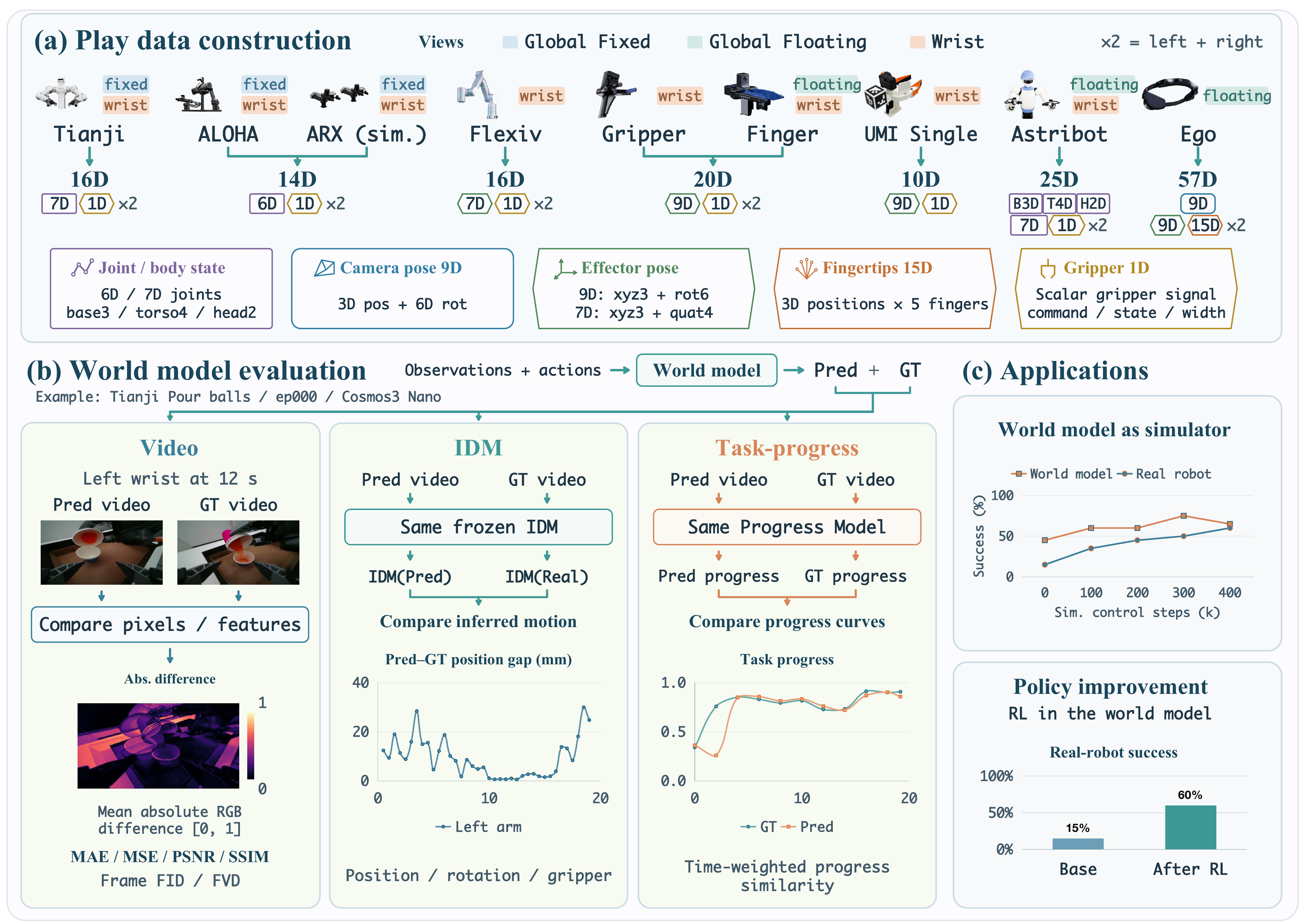}

    \caption{\textbf{RoboWorld100 pipeline.}
    (a) Collection platforms, camera views, and action representations.
    (b) Action-conditioned generation and evaluation.
    (c) Learned-simulator applications for policy evaluation and reinforcement learning.}
    \label{fig:pipeline}
\end{figure}

%% file: section/model_training.tex
\paragraph{Data processing and model training.}
\label{sec:model_training}
Source-specific adapters align observations with recorded or reconstructed motion to form synchronized video--action sequences while preserving platform-specific action semantics (Appendix~\ref{app:data_processing}). We filter invalid segments, partition data by source episode, and estimate normalization statistics from training data only. Model-specific interfaces then arrange single-view or multi-view observations and encode actions as numerical sequences or control videos, supporting training across tasks and collection platforms. We fine-tune pretrained action-conditioned world models to predict future frames from initial observations and action sequences, following each model’s native conditioning interface and retaining its original generative objective (Appendix~\ref{app:training_details}).

%% file: section/evaluation.tex
\subsection{Evaluation Protocol}
\label{sec:evaluation}

An adapted world model should reproduce both the motion caused by an action and its effect on the ongoing interaction. We evaluate paired generated and reference videos from the same test episode under matched initial observations, recorded actions, timestamps, and camera views. Visual quality, action consistency, and task-progress consistency provide complementary measurements, reported separately rather than combined into a single score. We further assess long-horizon stability by tracking how these metrics evolve during continuous rollouts. Aggregation details appear in Appendix~\ref{app:evaluation_details}; Section~\ref{sec:applications} evaluates downstream policy success using task-completion labels.

\subsubsection{Video Generation Quality}

We assess visual fidelity through pixel-level reconstruction (MAE, MSE, and PSNR), structural similarity (SSIM~\citep{wang2004image}), and feature-distribution agreement. The latter is measured by Frame FID~\citep{heusel2017gans} and FVD (R3D-18)~\citep{unterthiner2019towards,tran2018closer}, computed over frame and clip features within each task, respectively. These metrics quantify visual agreement with real executions, complementing the action- and task-level evaluations below.

\subsubsection{Action Consistency}

Action consistency measures whether generated videos depict the motion observed when the supplied actions are executed in the reference environment. Since camera configurations and action representations vary across platforms, we train platform-specific inverse dynamics models (IDMs) on collected videos and motion labels. Within each platform, all evaluated world models share a frozen IDM and the same visual inputs and sampling protocol. The IDM independently estimates motion and endpoint states from matched generated and reference video windows, and we compare the two predictions.

For robot and tool platforms, we report position error (Euclidean distance in mm), rotation error (geodesic angle in degrees), and gripper error (absolute difference normalized by the IDM training range). These components are averaged separately over valid windows and effectors within each trajectory. For Ego recordings, we separately report camera and wrist pose errors and fingertip position errors. The resulting discrepancies measure motion consistency under the IDM without establishing the correctness of contact or object dynamics. IDM inputs, motion representations, and metric definitions are detailed in Appendix~\ref{app:idm_evaluation}.

\subsubsection{Task-Progress Consistency}

Task-progress consistency assesses whether generated videos reproduce the advancement, stagnation, and regression observed in real execution. A fixed progress model, Robometer~\citep{liang2026robometer}, independently estimates real and generated progress, $p_j,\hat p_j\in[0,1]$, using the same task description and camera view and only video frames observed up to timestamp $t_j$.

\begin{samepage}
We compare the curves at matched physical timestamps $t_0<\cdots<t_K$ without temporal warping. Let $e_j=|p_j-\hat p_j|$ denote their absolute discrepancy. We convert the time-averaged discrepancy into a similarity score using trapezoidal integration:
\begin{equation}
S_{\mathrm{prog}}
=100\left[
1-\frac{1}{t_K-t_0}
\sum_{j=0}^{K-1}
\frac{e_j+e_{j+1}}{2}(t_{j+1}-t_j)
\right].
\label{eq:progress_similarity}
\end{equation}
\end{samepage}
Time weighting accounts for unequal sampling intervals. Higher scores in $[0,100]$ indicate closer agreement with estimated real-video progress, rather than task success. Sampling and integration details appear in Appendix~\ref{app:robometer_evaluation}.

\subsubsection{Long-Horizon Stability}
\label{sec:long_horizon_protocol}

To measure how prediction quality changes during continuous rollout, we divide each long trajectory into three equal-duration stages. For metric $m$, let $q_m^{(k)}$ denote its score in stage $k$. We define temporal degradation as
\begin{equation}
\begin{aligned}
D_m &= \sigma_m\bigl(q_m^{(3)}-q_m^{(1)}\bigr),\\
\sigma_m&=\begin{cases}
-1, & m\in\{\mathrm{PSNR},\mathrm{SSIM},S_{\mathrm{prog}}\},\\
\phantom{-}1, & \text{error metrics}.
\end{cases}
\end{aligned}
\label{eq:temporal_degradation}
\end{equation}
Positive values indicate deterioration. We retain all three stage scores alongside $D_m$, since small changes alone do not imply accurate predictions. Generation continues across stage boundaries, and progress estimates retain their original causal history. Video fidelity, local motion discrepancy, and progress consistency are analyzed separately; implementation and uncertainty estimation appear in Appendix~\ref{app:long_horizon_protocol}.

\paragraph{Evaluator validation.}
Held-out reference-video tests show lower IDM position errors than zero motion across eight non-Ego platforms, with motion-distance correlations of $0.762$--$0.942$. Three annotators independently assess 52 anonymized progress comparisons. The metric agrees with 35/37 decisive majority preferences (94.6\%), with 15 majority ties. Per-platform errors, sensitivity diagnostics, and human-study details appear in Appendices~\ref{app:idm_validation} and~\ref{app:progress_validation}.

%% file: section/applications.tex
\subsection{Applications}
\label{sec:applications}

A world model adapted to a collection of micro-worlds can serve as a closed-loop simulator: a policy acts on the current observations, the model predicts the resulting observations, and these predictions condition the next decision. We distinguish two uses: estimating the performance of a fixed policy and providing interactions to improve it. These applications test whether predictive consistency translates into useful decision-making feedback.

\subsubsection{Policy Success-Rate Estimation}
\label{sec:application_policy_evaluation}

An ideal world-model simulator should faithfully capture the dynamical consequences of actions, with policy execution closely matching that in the real world. A high-fidelity world model can therefore accurately estimate policy performance, reducing the substantial resource costs of real-robot evaluation.

\Needspace{10\baselineskip}
\subsubsection{In-Model Reinforcement Learning and Transfer}
\label{sec:application_rl}

When a world model achieves sufficient physical fidelity, a key application is to serve as a simulator for reinforcement learning~\citep{jiang2025world4rl,zhu2025wmpo,jiang2026wovr,yin2026playworld}. We therefore use SAC~\citep{haarnoja2018sac} with DSRL~\citep{wagenmaker2025dsrl} to evaluate the effectiveness of our world model. With the base policy $\pi_{0.5}$~\citep{intelligence2025pi05} frozen, we optimize a latent-noise policy:

\begin{equation}
\begin{aligned}
\mathcal{L}_{\pi}(\phi)
&=\mathbb{E}_{x\sim\mathcal{D},\,z\sim\pi_\phi(\cdot\mid x)}
\Bigl[\alpha\log\pi_\phi(z\mid x)\\
&\quad-\min_{1\leq j\leq N_Q}Q_{\omega_j}(x,z)
+\beta\mathcal{L}_{\mathrm{KL}}(x)\Bigr].
\end{aligned}
\label{eq:rl_actor}
\end{equation}

\begin{equation}
\mathcal{L}_{\mathrm{KL}}(x)
=D_{\mathrm{KL}}\!\left(
\pi_\phi(\cdot\mid x)\,\Vert\,\pi_{\mathrm{ref}}(\cdot\mid x)
\right).
\label{eq:rl_kl}
\end{equation}

Here, $\pi_\phi$ is the latent-noise policy. The reference policy $\pi_{\mathrm{ref}}$ is a frozen copy of $\pi_\phi$ at its near-zero-noise initialization. The KL regularizer limits excessive deviation of the learned noise distribution from its frozen reference.

The $N_Q$ critics $Q_{\omega_j}$ approximate the action-value function $Q^{\pi_\phi}$ of the latent-noise policy in the world model. We define the value function and reward as
\begin{equation}
\begin{aligned}
Q^{\pi_\phi}(x_t,z_t)
&=\mathbb{E}_{\pi_\phi}\!\left[
\sum_{m=0}^{T-t-1}\gamma^{Km}r_{t+m}
\,\middle|\,x_t,z_t\right],\\
r_t&=-1+r_t^{\mathrm{progress}}+r_t^{\mathrm{dynamics}}.
\end{aligned}
\label{eq:rl_q_value}
\end{equation}
where $\gamma$ is the per-action discount factor and $T$ is the terminal decision step. The constant $-1$ penalizes elapsed time at each decision step, encouraging faster task completion. The progress term $r_t^{\mathrm{progress}}$ is the task-completion score predicted by the general-purpose reward model Robometer~\citep{liang2026robometer}, while $r_t^{\mathrm{dynamics}}$ penalizes motion to maintain the executability of the optimized policy on the real robot, including command-correction, velocity, and acceleration penalties detailed in Appendix~\ref{app:rl_transfer}. We terminate training trajectories when Robometer's predicted success probability exceeds a task-specific threshold, avoiding learning from subsequent idle states.

%% file: section/experiments.tex
\section{Experiments}
\label{sec:experiments}
\begingroup
\widowpenalty=10000
\clubpenalty=10000
\setlength{\textfloatsep}{12pt plus 2pt minus 2pt}

\subsection{World-Model Prediction}
\label{sec:wm_diagnosis}

\input{section/world_model_complete_results}

Our evaluation spans ten interaction categories and nine collection platforms. We compare Cosmos Nano and Cosmos Edge~\citep{nvidia2026cosmos3}, GigaWorld, and DreamDojo-2B~\citep{gao2026dreamdojo} using shared training episodes and held-out trajectories within each platform. Model-specific adaptation is described in Appendix~\ref{app:training_details}.

Table~\ref{tab:world_model_results} summarizes overall prediction quality. Cosmos Edge has higher PSNR and SSIM and lower gripper error than Cosmos Nano, while Cosmos Nano has smaller position and rotation discrepancies and higher progress consistency. Localized interaction errors can affect task progression while contributing little to image-level differences. Measuring visual resemblance, motion agreement, and task advancement therefore provides complementary evidence for model comparison.

\input{section/platform_results}

Table~\ref{tab:platform_results} shows platform-dependent rankings. On Flexiv, GigaWorld has the highest PSNR, largest position error, and lowest progress consistency. On Tianji, DreamDojo-2B has the lowest FVD, while Cosmos Nano has the lowest position error and highest progress consistency. On Astribot, DreamDojo-2B leads in FVD and progress, while Cosmos Edge has lower motion errors. These mean-score comparisons show how model selection depends on both platform and evaluation dimension.

\subsection{Long-Horizon Stability}
\label{sec:long_horizon_stability}

We apply the three-stage protocol in Section~\ref{sec:long_horizon_protocol} to five continuous Long rollout trajectories per task on the shared tasks. Generation proceeds without restarts; we report early, middle, and late scores with whole-trajectory bootstrap intervals, together with the change from early to late.

\input{section/long_horizon_figure}
\input{section/long_horizon_results}

\subsection{Effect of Play Data}
\label{sec:play_data_effect}

We compare Cosmos Edge trained on \textit{Task-centered data}, collected to complete prescribed tasks, and RoboWorld100 training data (\textit{Play}), collected through task-relevant exploration. We match training-frame exposure and optimizer updates using length-matched episode crops, equal counts of fixed-length windows, and identical window repetitions and batch sizes (Appendix~\ref{app:play_comparison_protocol}). On this controlled subset, Play improves visual quality, action consistency, and task-progress consistency (Table~\ref{tab:play_data_results}).

\subsection{Policy Success-Rate Estimation}
\label{sec:policy_estimation}

We compare the same policy on the real robot and in two learned simulators: one trained on RoboWorld100 training data (\textit{Ours}) and the other on task-centered data collected separately for comparison (\textit{Task-centered}). For each of four Tianji tasks, we fine-tune a separate $\pi_{0.5}$ policy on 80 teleoperated expert demonstrations and run ten trials per task in each environment. Table~\ref{tab:policy_success_estimation} reports their success rates. Using RoboWorld100 training data reduces the mean absolute gap to real-robot success from 40 to 15 percentage points relative to the task-centered baseline, supporting more faithful policy-performance estimation.

\begin{table}[!htbp]
\noindent\begin{minipage}[t]{0.485\linewidth}
  \vspace{0pt}
  \captionsetup{type=table}
  \input{section/play_data_results}
\end{minipage}\hfill
\begin{minipage}[t]{0.485\linewidth}
  \vspace{0pt}
  \captionsetup{type=table}
  \input{section/policy_success_results}
\end{minipage}
\end{table}

\subsection{In-Model Reinforcement Learning and Real-Robot Transfer}
\label{sec:rl_transfer}

\noindent\begin{minipage}[t]{0.485\linewidth}
  \vspace{0pt}
  {\captionsetup{type=table}
   \input{section/rl_transfer_results}}
  \vspace{7pt}
  We compare DSRL in Task-centered and Play-trained simulators on three Tianji tasks, matching base policies, DSRL settings, simulator-training budgets, and interaction budgets.

  \smallskip
  \raggedright
  Each policy uses 80 demonstrations, disjoint from world-model training, for SFT and RL initial states. Each resulting policy receives 20 real-robot trials per task with randomized initial positions and background \mbox{perturbations (Table~\ref{tab:rl_transfer})}.
\end{minipage}\hfill
\begin{minipage}[t]{0.485\linewidth}
  \vspace{0pt}
  \captionsetup{type=figure}
  \input{section/rl_transfer_figure}
\end{minipage}\par

Mean success is 26.7\% for base policies, 33.3\% for Task-centered DSRL, and 63.3\% for Play DSRL. Play yields higher observed success on all three tasks, with a 30-point average advantage. Figure~\ref{fig:rl_pouring_transfer} shows improvement during Play-based optimization and a remaining sim-to-real gap.
\endgroup

%% file: section/world_model_complete_results.tex
\begin{table}[!b]
\centering
\captionsetup{position=top,skip=4pt}
\caption{\textbf{World-model prediction on the Evaluation split.}}
\label{tab:world_model_results}
\begingroup\small
\setlength{\tabcolsep}{2pt}
\renewcommand{\arraystretch}{1.12}
\begin{tabular*}{\linewidth}{@{\extracolsep{\fill}}l*{6}{r}@{\hspace{8pt}}*{3}{r}@{\hspace{8pt}}r@{}}
\toprule
\multirow{3}{*}{\textbf{Model}} & \multicolumn{6}{c}{\cellcolor[gray]{0.94}\textbf{Video quality}} & \multicolumn{3}{c}{\cellcolor[gray]{0.94}\textbf{Action consistency}} & \multicolumn{1}{c}{\cellcolor[gray]{0.94}\textbf{Progress}} \\
\cmidrule(lr){2-7}\cmidrule(lr){8-10}\cmidrule(l){11-11}
& \multicolumn{1}{c}{MAE $\downarrow$} & \multicolumn{1}{c}{MSE $\downarrow$} & \multicolumn{1}{c}{PSNR $\uparrow$} & \multicolumn{1}{c}{SSIM $\uparrow$} & \multicolumn{1}{c}{Frame FID $\downarrow$} & \multicolumn{1}{c}{FVD $\downarrow$} & \multicolumn{1}{c}{Pos. $\downarrow$} & \multicolumn{1}{c}{Rot. $\downarrow$} & \multicolumn{1}{c}{Grip. $\downarrow$} & \multicolumn{1}{c}{Score $\uparrow$} \\
& & & \multicolumn{1}{c}{\scriptsize(dB)} & & & & \multicolumn{1}{c}{\scriptsize(mm)} & \multicolumn{1}{c}{\scriptsize(${}^\circ$)} & \multicolumn{1}{c}{\scriptsize(norm.)} & \multicolumn{1}{c}{\scriptsize(0--100)} \\
\midrule
Cosmos Nano & \textbf{0.0590} & 0.0149 & 18.72 & 0.6531 & \textbf{19.12} & \textbf{9.67} & \textbf{11.09} & \textbf{2.07} & 0.0189 & \textbf{91.85} \\
Cosmos Edge & 0.0592 & \textbf{0.0147} & \textbf{18.86} & \textbf{0.6543} & 23.56 & 12.93 & 11.43 & 2.09 & \textbf{0.0174} & 91.26 \\
GigaWorld$^{\dagger}$ & 0.0794 & 0.0217 & 17.10 & 0.5848 & 34.90 & 18.48 & 16.28 & 2.88 & 0.0239 & 89.23 \\
DreamDojo-2B & 0.0624 & 0.0161 & 18.42 & 0.6410 & 24.75 & 10.19 & 12.07 & 2.28 & 0.0200 & 91.70 \\
\bottomrule
\end{tabular*}
\par\smallskip
\begin{minipage}{\linewidth}\footnotesize
Categories receive equal weight. Video/progress cover all platforms for Cosmos and DreamDojo-2B, and the non-Ego subset for GigaWorld$^{\dagger}$. IDM aggregates use non-Ego platforms with the independent Gripper subset (Appendix~\ref{app:idm_validation}). FVD uses R3D-18.
\end{minipage}
\endgroup
\end{table}

%% file: section/platform_results.tex
\begin{table}[!htb]
\centering
\caption{\textbf{Evaluation results by collection platform.} Tasks are equally weighted.}
\label{tab:platform_results}
\begingroup\fontsize{8.5}{10}\selectfont
\setlength{\tabcolsep}{1.5pt}
\renewcommand{\arraystretch}{1.10}
\newcommand{\platformcategory}[2]{\begingroup\setlength{\fboxsep}{0pt}\colorbox[gray]{0.95}{\parbox[c][#1][c]{53pt}{\raggedright\hspace*{3pt}#2}}\endgroup}
\noindent\textbf{(a) Platform-wise evaluation}\par\smallskip
\begin{tabular*}{\linewidth}{@{\extracolsep{\fill}}lll*{9}{r}@{}}
\toprule
\multicolumn{3}{@{}l}{\rlap{\color[gray]{0.93}\rule[-3.45pt]{\linewidth}{11.5pt}}\hspace{3pt}\textbf{Platform}} & \multicolumn{1}{c}{\textbf{ALOHA}} & \multicolumn{1}{c}{\textbf{Tianji}} & \multicolumn{1}{c}{\textbf{Flexiv}} & \multicolumn{1}{c}{\textbf{Astribot}} & \multicolumn{1}{c}{\textbf{Finger}} & \multicolumn{1}{c}{\textbf{Gripper}} & \multicolumn{1}{c}{\textbf{UMI}} & \multicolumn{1}{c}{\textbf{Sim.}} & \multicolumn{1}{c}{\textbf{Ego}} \\
\midrule
\multirow{12.84}{*}{\platformcategory{\dimexpr130pt+2\aboverulesep+2\belowrulesep+2\cmidrulewidth\relax}{\shortstack[l]{\textbf{Video}\\\textbf{quality}}}} & \multirow{4}{*}{\shortstack[l]{PSNR $\uparrow$\\(dB)}} & Cosmos Nano & 18.08 & 21.66 & 17.50 & 16.77 & \textbf{17.20} & \textbf{18.36} & 22.66 & 19.87 & \textbf{20.13} \\
 &  & Cosmos Edge & \textbf{18.59} & \textbf{22.47} & 17.98 & \textbf{18.28} & 16.99 & 18.01 & \textbf{23.19} & \textbf{20.80} & 20.07 \\
 &  & GigaWorld & 17.42 & 21.04 & \textbf{18.36} & 16.98 & 16.43 & 15.90 & 20.13 & 19.01 & -- \\
 &  & DreamDojo-2B & 17.72 & 22.07 & 17.49 & 17.97 & 16.78 & 17.63 & 21.75 & 20.04 & 19.91 \\
\cmidrule(l){2-12}
 & \multirow{4}{*}{\shortstack[l]{SSIM $\uparrow$\\($\times100$)}} & Cosmos Nano & 72.50 & 82.98 & 68.82 & 62.28 & \textbf{55.00} & \textbf{57.62} & 74.73 & 81.09 & \textbf{75.33} \\
 &  & Cosmos Edge & \textbf{73.65} & \textbf{84.16} & 70.35 & \textbf{66.28} & 53.88 & 56.56 & \textbf{76.67} & \textbf{82.69} & 75.28 \\
 &  & GigaWorld & 70.44 & 81.53 & \textbf{71.18} & 63.02 & 52.35 & 48.52 & 63.90 & 77.60 & -- \\
 &  & DreamDojo-2B & 71.57 & 83.87 & 68.63 & 65.60 & 53.46 & 55.33 & 71.26 & 81.52 & 74.13 \\
\cmidrule(l){2-12}
 & \multirow{4}{*}{FVD $\downarrow$} & Cosmos Nano & 12.04 & 13.01 & 8.06 & 8.36 & \textbf{12.43} & \textbf{7.95} & \textbf{5.07} & 10.67 & \textbf{10.54} \\
 &  & Cosmos Edge & \textbf{10.87} & 11.49 & 8.48 & 8.08 & 19.35 & 10.95 & 5.88 & \textbf{9.27} & 21.75 \\
 &  & GigaWorld & 22.76 & 16.06 & 10.99 & 15.63 & 20.57 & 18.90 & 8.58 & 19.46 & -- \\
 &  & DreamDojo-2B & 11.38 & \textbf{9.77} & \textbf{7.55} & \textbf{7.66} & 12.54 & 10.53 & 7.25 & 10.32 & 10.58 \\
\midrule
\multirow{12.84}{*}{\platformcategory{\dimexpr130pt+2\aboverulesep+2\belowrulesep+2\cmidrulewidth\relax}{\shortstack[l]{\textbf{Action}\\\textbf{consistency}}}} & \multirow{4}{*}{\shortstack[l]{Position\\$\downarrow$ (mm)}} & Cosmos Nano & \textbf{18.14} & \textbf{10.05} & 16.97 & 17.35 & \textbf{6.75} & \textbf{9.56} & \textbf{8.15} & \textbf{14.70} & \multicolumn{1}{c}{\multirow{12.84}{*}{\shortstack{See\\(b)}}} \\
 &  & Cosmos Edge & 18.49 & 10.14 & \textbf{16.66} & \textbf{14.67} & 7.19 & 10.40 & 8.41 & 14.86 &  \\
 &  & GigaWorld & 24.28 & 13.01 & 17.45 & 16.27 & 11.53 & 16.37 & 13.53 & 18.16 &  \\
 &  & DreamDojo-2B & 19.84 & 11.36 & 16.86 & 14.93 & 7.63 & 11.03 & 9.67 & 15.68 &  \\
\cmidrule(l){2-11}
 & \multirow{4}{*}{\shortstack[l]{Rotation\\$\downarrow$ (${}^\circ$)}} & Cosmos Nano & \textbf{4.92} & \textbf{2.64} & 2.72 & 2.84 & \textbf{1.71} & \textbf{1.11} & \textbf{1.16} & \textbf{4.65} &  \\
 &  & Cosmos Edge & 5.04 & 2.72 & \textbf{2.67} & \textbf{1.91} & 1.78 & 1.22 & \textbf{1.16} & 4.81 &  \\
 &  & GigaWorld & 6.15 & 3.49 & 2.78 & 2.07 & 2.60 & 2.04 & 1.84 & 5.60 &  \\
 &  & DreamDojo-2B & 5.42 & 3.11 & 2.74 & 2.10 & 1.93 & 1.35 & 1.26 & 5.24 &  \\
\cmidrule(l){2-11}
 & \multirow{4}{*}{\shortstack[l]{Gripper $\downarrow$\\($\times100$)}} & Cosmos Nano & 3.92 & 2.53 & 3.40 & 1.25 & \textbf{1.84} & 1.26 & \textbf{1.82} & \textbf{1.87} &  \\
 &  & Cosmos Edge & 2.23 & \textbf{2.35} & \textbf{3.30} & \textbf{1.24} & 1.88 & \textbf{1.20} & 1.85 & 1.88 &  \\
 &  & GigaWorld & \textbf{2.07} & 2.46 & 3.95 & 1.34 & 2.91 & 1.71 & 3.06 & 2.17 &  \\
 &  & DreamDojo-2B & 2.28 & 2.79 & 3.36 & 2.41 & 2.19 & 1.26 & 2.18 & 2.30 &  \\
\midrule
\multirow{4}{*}{\platformcategory{44pt}{\shortstack[l]{\textbf{Task}\\\textbf{progress}}}} & \multirow{4}{*}{\shortstack[l]{Similarity\\$\uparrow$ (0--100)}} & Cosmos Nano & \textbf{90.89} & \textbf{92.04} & 81.46 & 90.89 & \textbf{92.52} & \textbf{94.27} & 90.44 & 94.03 & \textbf{90.39} \\
 &  & Cosmos Edge & 90.38 & 91.06 & 80.53 & 91.04 & 92.22 & 93.55 & 89.92 & \textbf{94.40} & 89.67 \\
 &  & GigaWorld & 84.75 & 89.06 & 78.57 & 89.36 & 88.11 & 91.83 & 87.61 & 93.62 & -- \\
 &  & DreamDojo-2B & 90.24 & 91.46 & \textbf{83.45} & \textbf{92.44} & 92.37 & 93.67 & \textbf{90.53} & 93.67 & 89.37 \\
\bottomrule
\end{tabular*}
\par\vspace{6pt}
\noindent\textbf{(b) Ego motion consistency (auxiliary)}\par\smallskip
\begin{tabular*}{\linewidth}{@{\extracolsep{\fill}}l*{8}{r}@{}}
\toprule
\rlap{\color[gray]{0.93}\rule[-3.45pt]{\linewidth}{11.5pt}}\hspace{3pt}\textbf{World model} & \multicolumn{2}{c}{\textbf{Camera}} & \multicolumn{3}{c}{\textbf{Left hand}} & \multicolumn{3}{c}{\textbf{Right hand}} \\
\cmidrule(lr){2-3}\cmidrule(lr){4-6}\cmidrule(l){7-9}
& \multicolumn{1}{c}{\shortstack{Position $\downarrow$\\(mm)}} & \multicolumn{1}{c}{\shortstack{Rotation $\downarrow$\\(${}^\circ$)}} & \multicolumn{1}{c}{\shortstack{Wrist pos. $\downarrow$\\(mm)}} & \multicolumn{1}{c}{\shortstack{Wrist rot. $\downarrow$\\(${}^\circ$)}} & \multicolumn{1}{c}{\shortstack{Fingertip $\downarrow$\\(mm)}} & \multicolumn{1}{c}{\shortstack{Wrist pos. $\downarrow$\\(mm)}} & \multicolumn{1}{c}{\shortstack{Wrist rot. $\downarrow$\\(${}^\circ$)}} & \multicolumn{1}{c}{\shortstack{Fingertip $\downarrow$\\(mm)}} \\
\midrule
Cosmos Nano & \textbf{30.92} & \textbf{2.00} & \textbf{40.96} & \textbf{8.21} & \textbf{10.42} & \textbf{43.34} & \textbf{7.96} & \textbf{9.20} \\
Cosmos Edge & 34.53 & 2.17 & 46.80 & 9.27 & 12.54 & 48.72 & 9.23 & 10.85 \\
DreamDojo-2B & 34.01 & 2.25 & 47.19 & 9.90 & 13.06 & 49.09 & 9.89 & 10.95 \\
\bottomrule
\end{tabular*}
\par\smallskip
{\footnotesize Gripper IDM uses the independent subset in Appendix~\ref{app:idm_validation}.}
\endgroup
\end{table}

%% file: section/long_horizon_figure.tex
\begin{figure}[!htbp]
\centering
\includegraphics[width=0.97\linewidth]{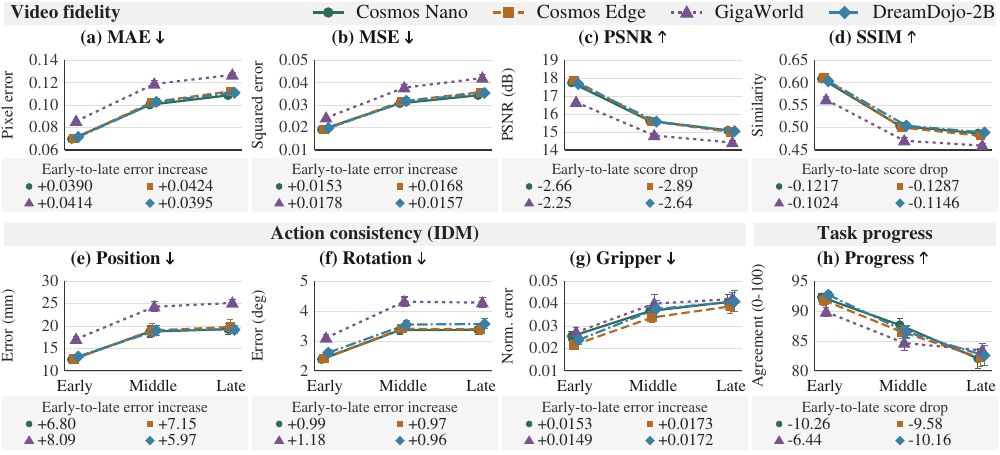}
\caption{Three-stage Long rollout performance of four models on shared tasks. Error bars indicate 95\% trajectory-bootstrap intervals. Bottom strips show Early-to-Late changes in the displayed units. MAE/MSE use $[0,1]$ pixels. Gripper errors use training-range normalization.}
\label{fig:long_horizon_stability}
\end{figure}

%% file: section/long_horizon_results.tex
All four models lose visual and progress consistency as motion error grows (Figure~\ref{fig:long_horizon_stability}). DreamDojo-2B has the smallest mean position-error increase, alongside a progress decline similar to Cosmos Nano. GigaWorld has the smallest PSNR drop and the lowest PSNR throughout. Its highest late-stage progress mean coexists with the largest position error. These results motivate reporting stage accuracy alongside temporal degradation across evaluation dimensions.

%% file: section/play_data_results.tex
\begingroup
\centering
\setlength{\abovecaptionskip}{0pt}
\setlength{\belowcaptionskip}{3pt}
\caption{Effect of play (Cosmos Edge).}
\label{tab:play_data_results}
\small
\setlength{\tabcolsep}{1.5pt}
\renewcommand{\arraystretch}{1.048}
\newsavebox{\playDataTableBox}
\sbox{\playDataTableBox}{%
\begin{tabular*}{\linewidth}{@{\extracolsep{\fill}}lcc@{}}
\toprule
\textbf{Metric} & \textbf{Task-centered} & \textbf{RoboWorld100} \\
\midrule
PSNR (dB) $\uparrow$ & 18.59 & \textbf{20.40} \\
SSIM $\uparrow$ & 0.7521 & \textbf{0.7956} \\
FVD $\downarrow$ & 30.99 & \textbf{16.01} \\
\midrule
Position (mm) $\downarrow$ & 15.53 & \textbf{12.24} \\
Rotation (${}^\circ$) $\downarrow$ & 3.64 & \textbf{2.92} \\
Gripper (norm.) $\downarrow$ & 0.0704 & \textbf{0.0209} \\
\midrule
Progress (0--100) $\uparrow$ & 85.35 & \textbf{89.71} \\
\bottomrule
\end{tabular*}%
}
\begin{adjustbox}{max width=\linewidth}
\usebox{\playDataTableBox}
\end{adjustbox}
\par\vspace{4pt}
\raggedright\footnotesize
Matched training budgets, equal task weights on the Evaluation split. FVD uses R3D-18.
\par
\endgroup

%% file: section/policy_success_results.tex
\begingroup
\centering
\setlength{\abovecaptionskip}{0pt}
\setlength{\belowcaptionskip}{3pt}
\caption{\vphantom{()}Fixed-policy success-rate estimation.}
\label{tab:policy_success_estimation}
\small
\setlength{\tabcolsep}{1.5pt}
\renewcommand{\arraystretch}{1.11}
\newsavebox{\policySuccessTableBox}
\sbox{\policySuccessTableBox}{%
\begin{tabular*}{\linewidth}{@{\extracolsep{\fill}}lccccc@{}}
\toprule
\multirow{2}{*}{\textbf{Task}} & \multicolumn{3}{c}{\textbf{Success rate}} & \multicolumn{2}{c}{$\boldsymbol{\Delta\mathrm{SR}}$ (pp) $\downarrow$} \\
\cmidrule(lr){2-4}\cmidrule(l){5-6}
& Real & \shortstack{Task-\\centered} & Ours & \shortstack{Task-\\centered} & Ours \\
\midrule
Pull a tissue & 7/10 & 10/10 & 8/10 & 30 & \textbf{10} \\
Roll a dice & 5/10 & 9/10 & 7/10 & 40 & \textbf{20} \\
Pour balls & 2/10 & 10/10 & 5/10 & 80 & \textbf{30} \\
Wipe & 8/10 & 9/10 & 8/10 & 10 & \textbf{0} \\
\midrule
Average & 55\% & 95\% & 70\% & 40 & \textbf{15} \\
\bottomrule
\end{tabular*}%
}
\begin{adjustbox}{max width=\linewidth}
\usebox{\policySuccessTableBox}
\end{adjustbox}
\par\vspace{4pt}
\raggedright\footnotesize
Training data: Task-centered / RoboWorld100 (Ours). $\Delta\mathrm{SR}$: absolute gap to real-robot success (pp).
\par
\endgroup

%% file: section/rl_transfer_results.tex
\begingroup
\centering
\small
\captionsetup{position=top,skip=5pt}
\caption{Real-robot success after DSRL.}
\label{tab:rl_transfer}
\setlength{\tabcolsep}{3pt}
\renewcommand{\arraystretch}{1.15}
\begin{tabular*}{\linewidth}{@{\extracolsep{\fill}}lccc@{}}
\toprule
Task & Base & \shortstack{Task-centered\\+ DSRL} & \shortstack{Play\\+ DSRL} \\
\midrule
Pour balls & 3/20 & 8/20 & \textbf{12/20} \\
Clean tea residue & 2/20 & 2/20 & \textbf{6/20} \\
Roll a dice & 11/20 & 10/20 & \textbf{20/20} \\
\midrule
\textbf{Average} & 26.7\% & 33.3\% & \textbf{63.3\%} \\
\bottomrule
\end{tabular*}
\par
\endgroup

%% file: section/rl_transfer_figure.tex
\centering
\setlength{\abovecaptionskip}{4pt}
\includegraphics[width=\linewidth,trim=102bp 8bp 170bp 8bp,clip]{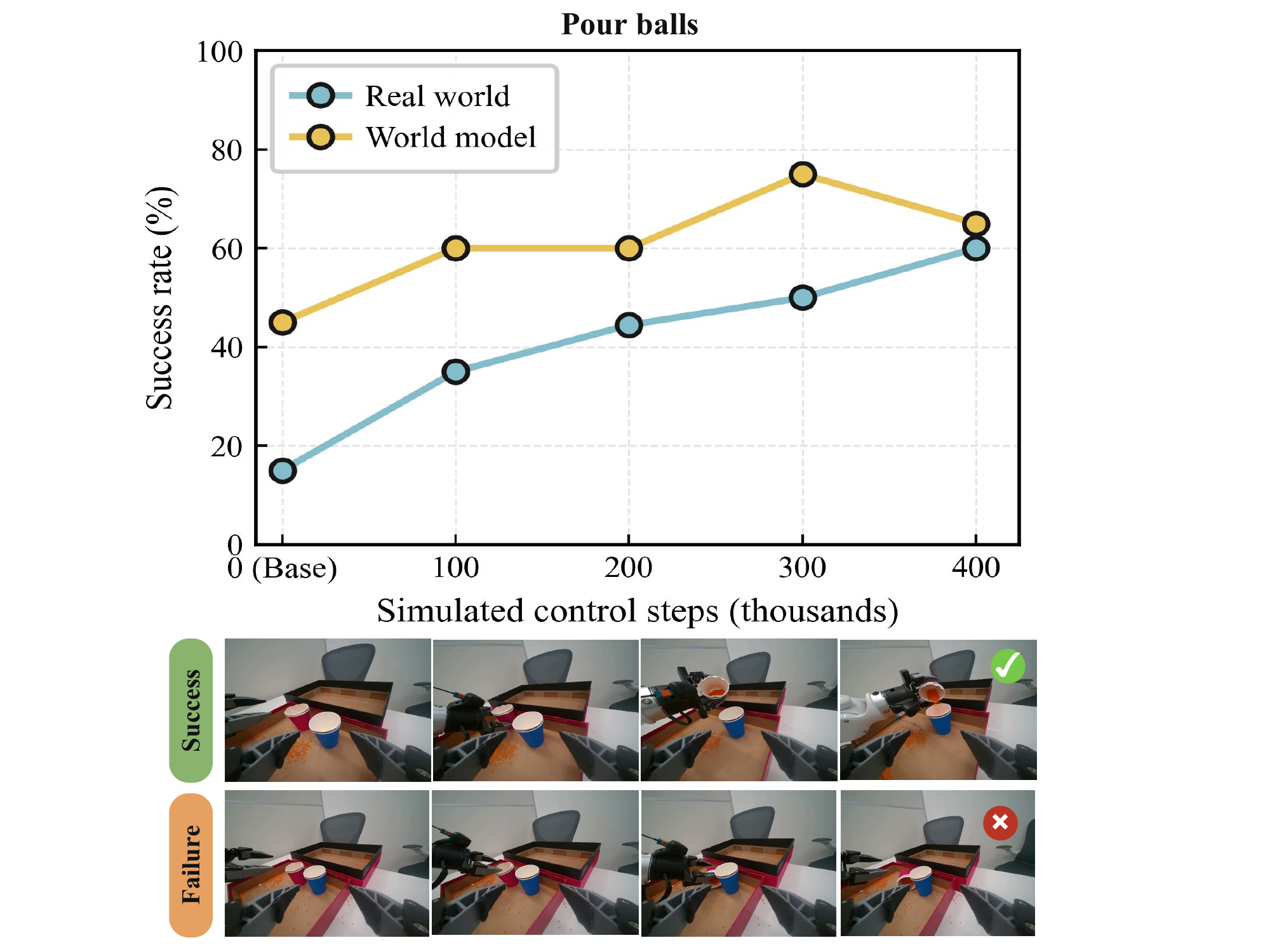}
\caption{Success rates and rollouts on Pour balls.}
\label{fig:rl_pouring_transfer}

%% file: section/conclusion.tex
\section{Conclusion}
\label{sec:discussion}

Extending RoboWorld100 toward broader learned simulation requires progress in both physical evaluation and interaction coverage. Our current metrics do not directly assess the correctness of contact and deformation, and the vision-language models we tested, including ChatGPT, were not reliable judges of these effects. Human-play coverage also depends on operator experience, scene design, and collection costs, leaving rare interactions and states encountered by learned policies potentially underrepresented. More targeted physical evaluation and collection guided by model errors are natural next steps.

Within these limits, RoboWorld100 provides a dataset and evaluation framework for adapting robot world models to diverse micro-worlds through task-relevant human play. Human knowledge guides exploration beyond prescribed task solutions across ten interaction categories and 104 task--platform settings. Paired evaluation measures visual quality, action consistency, and task-progress consistency while tracking long-horizon stability. Experiments support the value of play for prediction and policy evaluation, with in-model reinforcement learning improving real-robot success in the tested settings. These micro-worlds provide a measurable route toward reliable learned simulation.

%% file: appendix/contents.tex
\begingroup
\etocsettagdepth{main}{none}
\etocsettagdepth{appendix}{subsection}
\etocstandardlines
\etocsettocstyle{\section*{Appendix Contents}}{}
\setlength{\parskip}{0pt}
\tableofcontents
\endgroup
\clearpage

%% file: appendix/appendix_dataset.tex
\section{Dataset Catalog and Coverage}
\label{app:dataset_catalog}

This appendix records task identities, collection platforms, and dataset coverage. Processing and action definitions appear in Appendix~\ref{app:data_processing}; model adaptation and compute in Appendix~\ref{app:training_details}; evaluator implementation in Appendix~\ref{app:evaluation_details}; additional prediction results in Appendix~\ref{app:wm_diagnosis}; and policy evaluation and real-robot transfer in Appendix~\ref{app:policy_details}.

\subsection{Task inventory and annotation status}
\label{app:task_inventory}

Table~\ref{tab:task_catalog} lists 104 task--platform settings, grouped by the ten interaction categories in Table~\ref{tab:inventory_coverage}.

Primary categories reflect the main interaction requirement; a task may involve several interaction types. Goal descriptions remain fixed across successful, failed, and partial executions. The accompanying task-catalog file retains source-directory mappings and available split information.

\input{appendix/task_catalog}

\subsection{Task coverage and trajectory splits}
\label{app:dataset_statistics}

Table~\ref{tab:inventory_coverage} reports the number of task--platform settings in each interaction category.

\input{appendix/task_category_counts}

Following temporal alignment and quality filtering (Appendix~\ref{app:data_processing}), trajectories are grouped by task and collection platform. Splits are assigned at the level of the original collection episode. All camera views, resampled sequences, and temporal crops derived from an episode inherit the same assignment, preventing overlap between training and test data. Trajectory counts are computed from unique source episodes.

The standard experimental protocol specifies 100 training, 20 evaluation, and five long-rollout trajectories per setting. The evaluation split measures video prediction under recorded actions, while the long-rollout split assesses state consistency and error accumulation over extended autoregressive predictions. Model-selection data are held out from the training sources, and normalization statistics are estimated using only the training split. Evaluation and long-rollout trajectories are held fixed across compared models.

\paragraph{Participant consent.}
All participants in human-play data collection and human progress evaluation provided informed consent for the research use and public release of their data.


\clearpage
\subsection{Examples across interaction categories}
\label{app:category_examples}

\begin{figure}[H]
\centering
\includegraphics[width=0.96\linewidth,height=0.80\textheight,keepaspectratio]{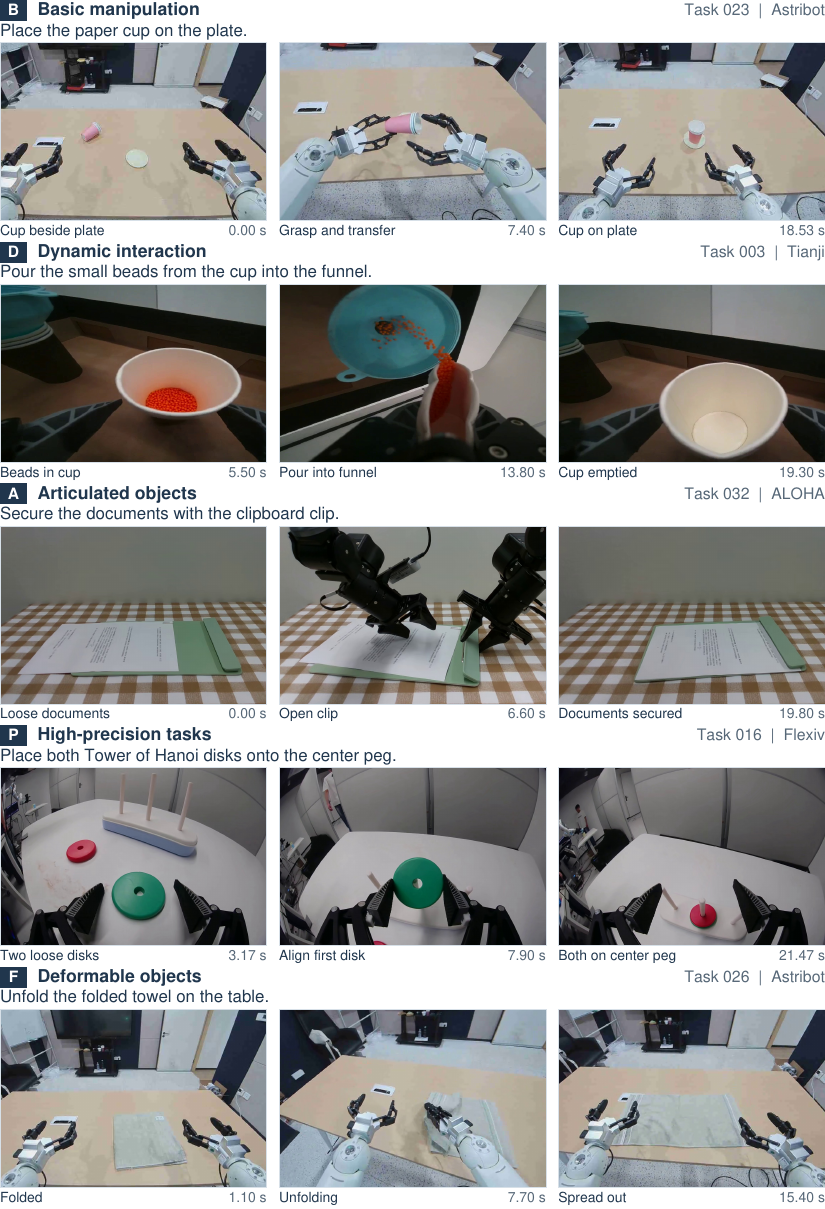}
\caption{\textbf{Collected trajectories across interaction categories (1/2).} Three chronological frames per category show object states and interaction stages. Each row uses one trajectory, one camera, and a fixed crop; timestamps indicate elapsed time. Task IDs refer to Table~\ref{tab:task_catalog}.}
\label{fig:collection_examples}
\end{figure}

\clearpage
\begin{figure}[H]
\centering
\includegraphics[width=0.96\linewidth,height=0.80\textheight,keepaspectratio]{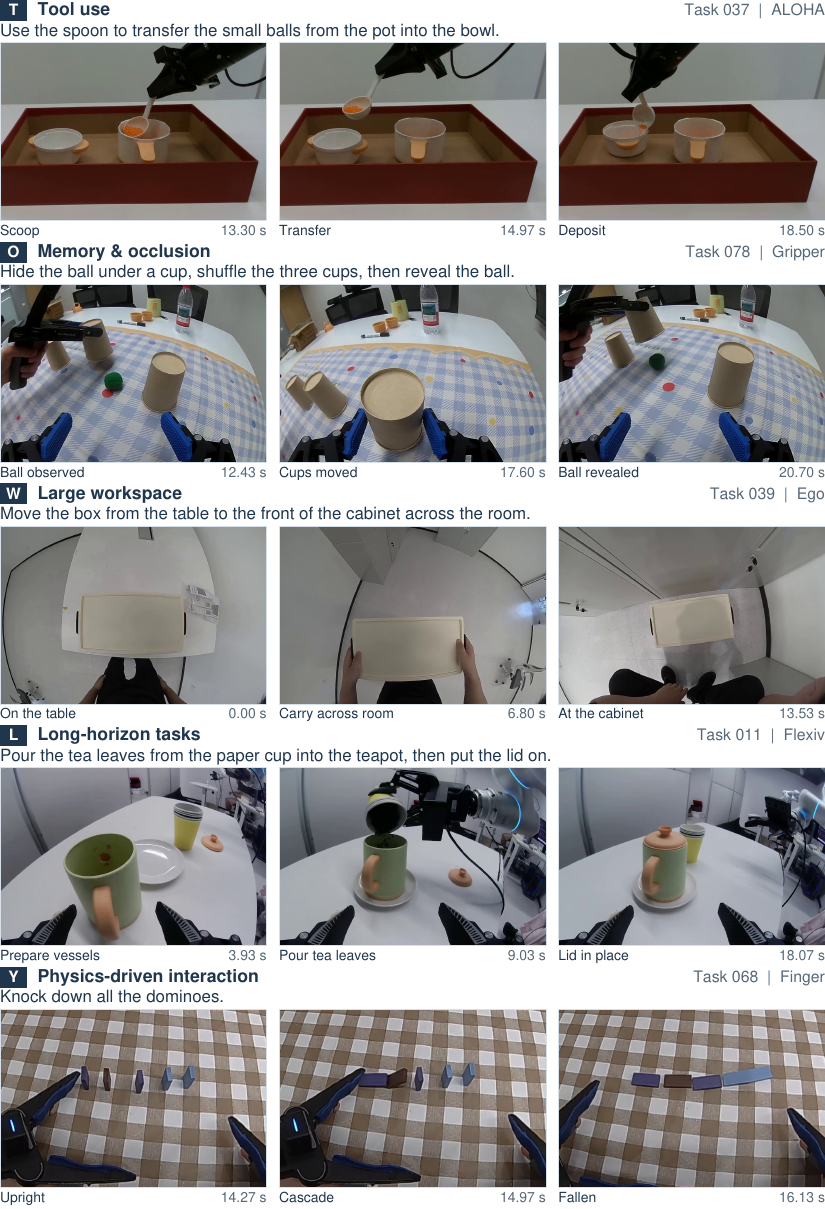}
\caption{\textbf{Collected trajectories across interaction categories (2/2).} Examples of tool use, memory and occlusion, large-workspace manipulation, long-horizon tasks, and physics-driven interaction. Frames follow the same convention as Figure~\ref{fig:collection_examples}.}
\label{fig:collection_examples_continued}
\end{figure}
\FloatBarrier

%% file: appendix/task_catalog.tex
\begingroup
\fontsize{9.2}{11.2}\selectfont
\setlength{\tabcolsep}{6pt}
\setlength{\extrarowheight}{1.2pt}
\setlength{\LTleft}{0pt plus 1fill}
\setlength{\LTright}{0pt plus 1fill}
\setlength{\LTcapwidth}{\linewidth}
\renewcommand{\arraystretch}{1.08}
\arrayrulecolor{black}
\begin{longtable}{@{}>{\raggedright\arraybackslash}p{0.065\linewidth} >{\raggedright\arraybackslash}p{\dimexpr0.790\linewidth-4\tabcolsep\relax} >{\raggedright\arraybackslash}p{0.145\linewidth}@{}}
\caption{\textbf{RoboWorld100 task catalog.} The 104 task--platform settings are grouped by primary interaction category. Original task IDs link descriptions to collection platforms.}\label{tab:task_catalog}\\[3pt]
\toprule
\textbf{ID} & \textbf{Task description} & \textbf{Platform} \\
\midrule
\endfirsthead
\multicolumn{3}{@{}l@{}}{\textbf{Table \thetable\enspace RoboWorld100 task catalog}\quad\textit{\footnotesize continued}}\\[5pt]
\toprule
\textbf{ID} & \textbf{Task description} & \textbf{Platform} \\
\midrule
\endhead
\bottomrule
\multicolumn{3}{@{}r@{}}{\footnotesize\itshape Continued on next page}\\
\endfoot
\bottomrule
\endlastfoot
\multicolumn{3}{@{}p{\linewidth}@{}}{\rule{0pt}{17pt}\textbf{01\quad Basic manipulation}\hfill{\footnotesize 22 tasks}\rule[-5pt]{0pt}{5pt}}\\*
009 & Turn the die so that the side with three dots faces up. & Tianji \\*
012 & Flip over the UNO card in the middle. & Flexiv \\*
022 & Pick out the green toy from the pile. & Astribot \\*
023 & Place the paper cup on the plate. & Astribot \\*
024 & Cover the small ball on the table with the paper cup. & Astribot \\*
031 & Place the phone on the phone stand. & ALOHA \\*
033 & Pick up the trash from the table and place it in the dustpan. & ALOHA \\*
034 & Flip the paper cup over. & ALOHA \\*
044 & Pick up the small ball with one gripper and pass it to the other gripper. & Finger \\*
048 & Use the gripper to transfer the small balls from one container to the other. & Finger \\*
056 & Separate the nested paper cups. & Finger \\*
060 & Stand the fallen yogurt bottle upright on the table. & Finger \\*
071 & Put the pen in the pencil case. & Gripper \\*
073 & Put the lid on the pot. & Gripper \\*
090 & Push the T-shaped block to the center of the table with the gripper. & Gripper \\*
092 & Rotate the T-shaped block on the table by 180 degrees. & Gripper \\*
094 & Pick up the small balls from the table and place them in the container. & Gripper \\*
095 & Stack the two plates. & Gripper \\*
097 & Put the three balls into the paper cup. & UMI Single \\*
099 & Place the paper cup on the plate. & UMI Single \\*
100 & Put the pen into the pen holder. & UMI Single \\*
102 & Show both sides of the power bank to the camera, then return it green-side up. & Simulation \\
\noalign{\penalty-10000}
\multicolumn{3}{@{}p{\linewidth}@{}}{\rule{0pt}{17pt}\textbf{02\quad Dynamic interaction}\hfill{\footnotesize 7 tasks}\rule[-5pt]{0pt}{5pt}}\\*
001 & Pour the particles from the red cup to the blue cup. & Tianji \\*
003 & Pour the small beads from the cup into the funnel. & Tianji \\*
047 & Pour the small balls from the toy bowl into the toy pot. & Finger \\*
077 & Use the plate to stop the rolling ball. & Gripper \\*
081 & Strike one ball with the gripper so it hits the ball in front and sends that ball into the dustpan. & Gripper \\*
093 & Catch the ball rolling down the ramp with the paper cup. & Gripper \\*
098 & Push the ball with the gripper to the black marker. & UMI Single \\
\midrule
\multicolumn{3}{@{}p{\linewidth}@{}}{\rule{0pt}{17pt}\textbf{03\quad Articulated objects}\hfill{\footnotesize 10 tasks}\rule[-5pt]{0pt}{5pt}}\\*
005 & Remove the clip from the documents. & Tianji \\*
032 & Secure the documents with the clipboard clip. & ALOHA \\*
038 & Attach the small clip to the paper. & Ego \\*
049 & Open the cabinet door with the gripper. & Finger \\*
050 & Unfold the phone stand. & Finger \\*
053 & Turn the knob. & Finger \\*
055 & Unzip the suitcase. & Finger \\*
061 & Align the toy screw and nut, then screw them together. & Finger \\*
064 & Open the drawer and put the bowl inside. & Finger \\*
083 & Open the notebook on the table. & Gripper \\
\midrule
\multicolumn{3}{@{}p{\linewidth}@{}}{\rule{0pt}{17pt}\textbf{04\quad High-precision tasks}\hfill{\footnotesize 25 tasks}\rule[-5pt]{0pt}{5pt}}\\*
010 & Draw a line connecting the two circles on the whiteboard with the marker. & Tianji \\*
014 & Plug the Ethernet cable into the docking station. & Flexiv \\*
015 & Stack the blocks on the table. & Flexiv \\*
016 & Place both Tower of Hanoi disks onto the center peg. & Flexiv \\*
017 & Arrange the three cylinders from smallest to largest, from left to right. & Flexiv \\*
018 & Insert the coin into the coin bank. & Flexiv \\*
019 & Place the egg in a slot in the egg tray. & Flexiv \\*
020 & Insert the straw into the milk tea cup. & Flexiv \\*
025 & Pass the chopstick through the ring on the table. & Astribot \\*
027 & Place two blocks side by side, then lay the third across them to form a bridge. & Astribot \\*
030 & Join the two blocks together. & Astribot \\*
040 & Unlock the cabinet with the key and open the door. & Ego \\*
043 & Insert the card into the card holder. & Ego \\*
045 & Nest one paper cup inside the other. & Finger \\*
046 & Draw a triangle on the board with the whiteboard marker. & Finger \\*
051 & Point to the patterns on the whiteboard with the marker. & Finger \\*
054 & Put the cap on the marker. & Finger \\*
057 & Insert the card reader into the computer's USB port. & Finger \\
\noalign{\penalty-10000}
\multicolumn{3}{@{}p{\linewidth}@{}}{\rule{0pt}{17pt}\textbf{04\quad High-precision tasks}\enspace{\normalfont\itshape\footnotesize continued}\hfill{\footnotesize 25 tasks}\rule[-5pt]{0pt}{5pt}}\\*
062 & Arrange the cylinders on the table in size order. & Finger \\*
069 & Place the rope in the groove. & Gripper \\*
074 & Insert each cylinder into the slot that matches its size. & Gripper \\*
075 & Put the cap on the USB card reader. & Gripper \\*
079 & Place two paper cups side by side, then stand the third on top of them. & Gripper \\*
085 & Plug the charger into the power strip. & Gripper \\*
088 & Place one wooden block on top of the other two. & Gripper \\
\midrule
\multicolumn{3}{@{}p{\linewidth}@{}}{\rule{0pt}{17pt}\textbf{05\quad Deformable objects}\hfill{\footnotesize 11 tasks}\rule[-5pt]{0pt}{5pt}}\\*
004 & Straighten the rope on the table. & Tianji \\*
007 & Pull out one tissue. & Tianji \\*
008 & Push the sponge into the paper cup. & Tianji \\*
026 & Unfold the folded towel on the table. & Astribot \\*
029 & Push the plush toy into the paper cup. & Astribot \\*
035 & Wrap the rope around the post on the table. & ALOHA \\*
036 & Cover the toys on the table with the towel. & ALOHA \\*
070 & Fold the towel. & Gripper \\*
072 & Flatten the towel. & Gripper \\*
076 & Tie a loose knot in the thick rope. & Gripper \\*
080 & Put the towel inside the small cabinet. & Gripper \\
\midrule
\multicolumn{3}{@{}p{\linewidth}@{}}{\rule{0pt}{17pt}\textbf{06\quad Tool use}\hfill{\footnotesize 9 tasks}\rule[-5pt]{0pt}{5pt}}\\*
002 & Sweep the tea leaves from the table into the dustpan with the small broom. & Tianji \\*
006 & Wipe the board clean with the eraser. & Tianji \\*
013 & Collect the scattered paper clips from the table with the magnet. & Flexiv \\*
021 & Press the stamp onto the ink pad, then stamp the white paper once. & Flexiv \\*
028 & Use the cardboard to gather the paper clips on the table into a pile. & Astribot \\*
037 & Use the spoon to transfer the small balls from the pot into the bowl. & ALOHA \\*
041 & Cut the paper strip along the black line with the scissors. & Ego \\*
052 & Use the tongs to transfer the small balls from one container to the other. & Finger \\*
086 & Sweep the small balls into the dustpan with the small shovel. & Gripper \\
\midrule
\multicolumn{3}{@{}p{\linewidth}@{}}{\rule{0pt}{17pt}\textbf{07\quad Memory \& occlusion}\hfill{\footnotesize 4 tasks}\rule[-5pt]{0pt}{5pt}}\\*
058 & Inspect the cards, turn them face down, then reveal the matching pair. & Finger \\*
063 & Put the cup in the drawer, close it, then reopen it and retrieve the cup. & Finger \\*
078 & Hide the ball under a cup, shuffle the three cups, then reveal the ball. & Gripper \\*
089 & Inspect the colored blocks, cover them, then uncover them in the specified color order. & Gripper \\
\midrule
\multicolumn{3}{@{}p{\linewidth}@{}}{\rule{0pt}{17pt}\textbf{08\quad Large workspace}\hfill{\footnotesize 2 tasks}\rule[-5pt]{0pt}{5pt}}\\*
039 & Move the box from the table to the front of the cabinet across the room. & Ego \\*
087 & Move the small box from the floor onto the table. & Gripper \\
\noalign{\penalty-10000}
\multicolumn{3}{@{}p{\linewidth}@{}}{\rule{0pt}{17pt}\textbf{09\quad Long-horizon tasks}\hfill{\footnotesize 10 tasks}\rule[-5pt]{0pt}{5pt}}\\*
011 & Pour the tea leaves from the paper cup into the teapot, then put the lid on. & Flexiv \\*
042 & Open the document pouch and put the documents inside. & Ego \\*
059 & Open the small case and put the items inside. & Finger \\*
065 & Move the stack of papers to the other table, then pick up the top sheet. & Finger \\*
066 & Close the notebook, put the pens in the pen holder, then place the cup on the plate. & Finger \\*
082 & Put the objects from the table inside the small cabinet. & Gripper \\*
084 & Fold the towel and put it inside the small cabinet. & Gripper \\*
101 & Place the croissant on the plate, with the plate and cup in their marked areas. & Simulation \\*
103 & Move the keyboard to the marked area and restore the surrounding obstacles. & Simulation \\*
104 & Place the yellow middle book in the marked area and restack the remaining books. & Simulation \\
\midrule
\multicolumn{3}{@{}p{\linewidth}@{}}{\rule{0pt}{17pt}\textbf{10\quad Physics-driven interaction}\hfill{\footnotesize 4 tasks}\rule[-5pt]{0pt}{5pt}}\\*
067 & Pull the sheet of paper out from under the objects. & Finger \\*
068 & Knock down all the dominoes. & Finger \\*
091 & Push the bottle to move it. & Gripper \\*
096 & Push the cylinder with the gripper so it rolls up the ramp. & Gripper \\
\end{longtable}
\arrayrulecolor{black}
\endgroup

%% file: appendix/task_category_counts.tex
\begin{table}[H]
\caption{Task-catalog coverage by primary interaction category.}
\label{tab:inventory_coverage}
\centering\small
\begin{tabular*}{\linewidth}{@{\extracolsep{\fill}}l r l r@{}}
\toprule
Primary category & Settings & Primary category & Settings \\
\midrule
Basic manipulation & 22 & Tool use & 9 \\
Dynamic interaction & 7 & Memory \& occlusion & 4 \\
Articulated objects & 10 & Large workspace & 2 \\
High-precision tasks & 25 & Long-horizon tasks & 10 \\
Deformable objects & 11 & Physics-driven interaction & 4 \\
\midrule
\multicolumn{3}{@{}l}{Total task--platform settings} & 104 \\
\bottomrule
\end{tabular*}
\end{table}

%% file: appendix/appendix_processing.tex
\section{Data Processing and Action Representations}
\label{app:data_processing}

This appendix describes how collection records are converted into synchronized video--action sequences, including the platform adapters and our Ego hand-motion reconstruction pipeline. Collection scenarios and task coverage are described in Section~\ref{sec:data_collection} and Appendix~\ref{app:dataset_catalog}; model training and IDM evaluation are detailed in Appendices~\ref{app:training_details} and~\ref{app:idm_evaluation}, respectively.

The pipeline standardizes episode organization and the preparation of model inputs through source-specific adapters. Each adapter specifies its action dimensions, units, coordinate conventions, and temporal correspondence according to the source representation. The resulting sequences share a sample structure while retaining distinct physical meanings across platforms.

\subsection{Episode assembly and temporal alignment}
\label{app:processing_alignment}

We process each continuous recording as a source episode. Camera streams, robot commands or states, sensor timestamps, and calibration records are decoded before constructing model inputs. For sources that require motion estimation, pose reconstruction precedes action conversion. Figure~\ref{fig:processing_pipeline} illustrates these stages on an Ego recording.

Video and motion records are matched on a common timeline within their shared time range. Camera order is fixed for each adapter, and the same spatial processing is applied to every frame. For $T$ observations, the model input contains $T-1$ transition conditions. Recorded commands at time $t$, measured states at time $t+1$, and relative motion from $t$ to $t+1$ are aligned according to their respective definitions, rather than being treated as interchangeable labels.

Valid segments and temporal windows retain their source episode and timestamps. All views and derived segments of an episode inherit the same training or test assignment (Appendix~\ref{app:dataset_statistics}). Recording quality is assessed separately from task outcome, so unsuccessful interactions remain usable when their observations and motion records are valid.

\subsection{Platform-specific video and action adapters}
\label{app:platform_adapters}

Table~\ref{tab:action_representations} summarizes the video and action interfaces used by our reference data adapters. The dimensions refer to world-model conditioning before any model-specific padding. Native records are retained alongside the converted representation.

\begin{table}[htbp]
\caption{\textbf{Platform-specific observations and action representations.} Camera-view types follow Figure~\ref{fig:pipeline}; dimensions refer to numerical conditions before model-specific encoding or padding.}
\label{tab:action_representations}
\centering\small
\setlength{\tabcolsep}{4pt}
\renewcommand{\arraystretch}{1.08}
\begin{tabularx}{\linewidth}{@{}>{\raggedright\arraybackslash}p{0.14\linewidth} >{\raggedright\arraybackslash}p{0.19\linewidth} >{\raggedright\arraybackslash}X r@{}}
\toprule
\textbf{Platform} & \textbf{Camera views} & \textbf{Action conditioning} & \textbf{Dim.} \\
\midrule
ALOHA & Fixed global; wrist & Next measured state: 6 joints and a gripper scalar per arm. & 14 \\
Tianji & Fixed global; wrist & Recorded command: 7 joints and a gripper target per arm. & 16 \\
ARX (sim.) & Fixed global; wrist & Next state: 6 measured joints and the applied gripper target per arm. & 14 \\
Flexiv & Wrist & TCP target relative to the current pose: translation (3), quaternion (4), and gripper target (1) per arm. & 16 \\
Astribot & Moving global; wrist & Next body state: base (3), torso (4), head (2), and 7 joints plus a gripper scalar per arm. & 25 \\
Gripper & Wrist & Relative tool pose (9) and calibrated gripper scalar (1) per side. & 20 \\
Finger & Moving global; wrist & Relative pose (9) and recorded gripper scalar (1) per side. & 20 \\
UMI Single & Wrist & Relative tool pose (9) and normalized opening width (1). & 10 \\
Ego & Moving global & Relative camera pose (9), plus relative wrist pose (9) and endpoint fingertip coordinates (15) per hand. & 57 \\
\bottomrule
\end{tabularx}
\par\smallskip
{\footnotesize\raggedright
View selection and spatial layout depend on the model interface. A 9D relative pose comprises 3D translation and 6D rotation in the starting frame. Next states and relative motions correspond to $t+1$ and $t\!\rightarrow\!t+1$, respectively; Ego fingertip coordinates use the endpoint wrist frame.
\par}
\end{table}

\paragraph{Robot records.}
ALOHA records a front view and two wrist views. Its 14D condition uses the measured state at $t+1$, ordered as six joints and one gripper value for each arm. The benchmark adapter places a $640\times360$ front image above two $320\times180$ wrist images, then adds two reflection-padded rows at the top and bottom to produce a $544\times640$ input (height $\times$ width).

Astribot records four views: the left and right eye cameras and one wrist camera on each arm. Its 25D condition uses the measured state at $t+1$, retaining the chassis, torso, both arms and grippers, and head coordinates. For the reported benchmark, the input adapter selects the left-eye and both wrist views and uses the $544\times640$ layout described above.

Tianji uses four views, arranged with the two eye cameras above the two wrist cameras. Its 16D condition selects zero-based indices $[0,\ldots,6,28,7,\ldots,13,29]$ from the recorded 30D command at $t$, preserving the left-arm/gripper and right-arm/gripper order at 10\,Hz. The benchmark adapter resizes each $960\times540$ view to $320\times180$, forms a $2\times2$ mosaic, removes its bottom 12 rows, and adds two reflection-padded rows at the top and bottom, yielding $352\times640$ inputs.

Flexiv uses both wrist views and expresses each recorded absolute TCP target in the corresponding current TCP frame. Each arm contributes translation (3), a unit quaternion in $wxyz$ order (4), and the unchanged gripper target (1), giving 16 dimensions. The visual adapter removes eight rows from both the top and bottom of each $1600\times1296$ image, resizes it to $320\times256$, and concatenates the two views into $256\times640$ video.

ARX (sim.) records a head view and two wrist views. Its 14D condition uses the next recorded state: six measured joint positions and the applied, normalized gripper target per arm. Since source observations are recorded after action execution, the adapter pairs observations at $t$ and $t+1$ with the state recorded at $t+1$.

\paragraph{Handheld collection.}
Gripper uses two wrist views; Finger uses two head views and two wrist views. The adapters match images, device-provided poses, and gripper signals to a 15\,Hz timeline by nearest timestamps; Finger additionally enforces a 40\,ms synchronization tolerance. For each side, consecutive poses define relative translation and rotation in the starting frame, with rotation encoded by the first two matrix columns. Appending the gripper value at the transition start yields ten dimensions per side, concatenated left then right. Gripper maps encoder values to $[0,1]$ using open/closed calibration, while Finger retains the raw scalar before training-set normalization.

UMI Single supplies one wrist view and timestamp-aligned tool trajectories and gripper widths from the upstream video--IMU reconstruction and calibration pipeline. Its native seven-dimensional state comprises position, a rotation vector, and opening width. Our model adapter selects matched observations and poses at 15\,Hz, converts consecutive tool poses to 3D relative translation and 6D rotation, and appends the opening width at the transition start. For the benchmark, widths are normalized to $[0,1]$ using the range observed in training episodes. The resulting 10D conditions are paired with the corresponding wrist-camera frames.

\subsection{Our Ego hand-motion reconstruction pipeline}
\label{app:ego_processing}

Ego collection records direct human interaction without robot joint commands. We implement a pipeline that combines the device's calibrated cameras and VIO with hand detection, HGGT~\citep{liu2026hggt} reconstruction, and MANO~\citep{romero2017embodied} hand geometry. Our implementation provides synchronization, camera-aware crop construction, geometric alignment, validity handling, and the conversion to world-model actions. The reconstruction uses all six available cameras, while the prediction model uses the main head view.

\begin{figure}[!t]
\centering
\includegraphics[width=\linewidth]{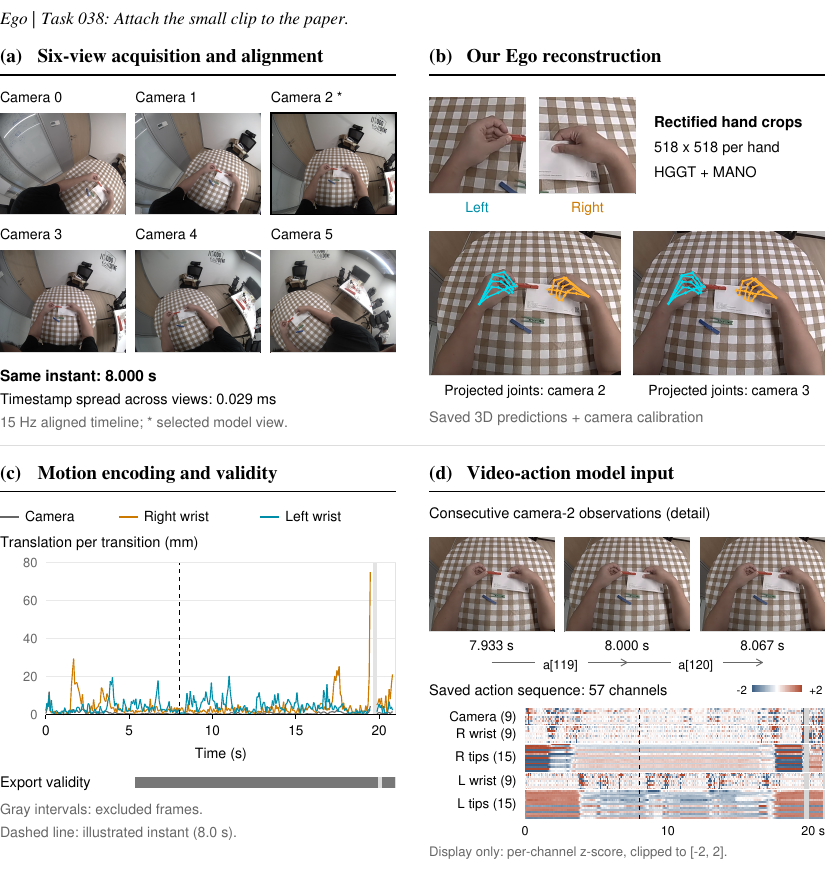}
\caption{\textbf{From an Ego recording to video--action inputs.} All panels use the same task-038 episode. (a) Six synchronized source views at 8.000\,s; camera 2 supplies the model video. (b) Calibrated hand crops and reconstructed joints projected into two views. (c) Camera and wrist translation per transition, with excluded frames shaded. (d) Consecutive observations and their paired actions, above the full 57-channel action sequence. Cyan and orange identify the left and right hands. Image crops in (b,d) aid visibility; the heatmap uses per-channel $z$-scores only for display. Joint overlays are saved reconstruction outputs, not pose ground truth.}
\label{fig:processing_pipeline}
\end{figure}

\paragraph{Synchronization and hand detection.}
We match the six image streams and VIO poses by timestamp, using a 1\,ms tolerance and consuming each source observation at most once. The synchronized timeline is sampled at 15\,Hz. A separate detector/tracker state is maintained for each camera, with left and right hands identified independently and a detection-confidence threshold of 0.3. Only short, bounded detection gaps of at most two sampled frames are interpolated when the surrounding boxes have compatible positions and scales.

\paragraph{Multi-view reconstruction.}
For each hand, at least two valid views are required. Using the calibrated Double Sphere camera model~\citep{usenko2018double}, we transform the detected regions into $518\times518$ virtual pinhole crops with a padding factor of 1.2. HGGT predicts hand pose and shape from these crops, and MANO produces the articulated hand mesh and 21 joints. We aggregate the shape parameters per hand across reliable frames and hold that shape fixed over the episode, while allowing articulation and global pose to change.

The reconstructed hand is then placed in the VIO world frame. Crop-space joint predictions are mapped back to calibrated camera rays. We initialize candidate global poses from view-pair triangulation and refine the rigid hand pose with a robust reprojection objective, keeping the MANO scale and articulation fixed during this alignment. Views with reprojection residuals above 20 pixels in crop coordinates are rejected; a fit requires at least two supporting views. If this fit fails, the implementation falls back to fitting global translation against the detected bounding boxes. Figure~\ref{fig:processing_pipeline}(b) shows the calibrated hand crops and reconstructed joints projected into two original camera views.

\paragraph{Coordinate frames and the 57D representation.}
Let $T_t^c$, $T_t^r$, and $T_t^l$ map the ego-camera, right-wrist, and left-wrist frames into the VIO world frame. The ego-camera frame is the midpoint of cameras 2 and 3: translations are averaged and rotations use the shortest-geodesic midpoint on $\mathrm{SO}(3)$. Wrist origins are MANO joint 0, with orientations given by the MANO root rotation.

For $x\in\{c,r,l\}$, we form
\begin{equation}
\Delta T_t^x=(T_t^x)^{-1}T_{t+1}^x,
\qquad
\mathbf d_t^x=\big[\Delta\mathbf p_t^x,\operatorname{rot6d}(\Delta R_t^x)\big]\in\mathbb R^9,
\label{eq:ego_relative_motion}
\end{equation}
where $\operatorname{rot6d}$ concatenates the first and second rotation-matrix columns. Thus translation is expressed in the starting camera or wrist frame. For each hand $h\in\{r,l\}$, fingertip $k$ is expressed in the endpoint wrist frame as
\begin{equation}
\mathbf q_{t+1,k}^h=(R_{t+1}^h)^\top
\big(\mathbf f_{t+1,k}^{h,\mathrm{world}}-\mathbf p_{t+1}^h\big),
\qquad k\in\{\text{thumb, index, middle, ring, little}\}.
\label{eq:ego_fingertip_coordinates}
\end{equation}
Stacking the five fingertip positions into $\mathbf q_{t+1}^{h}\in\mathbb R^{15}$, we obtain
\begin{equation}
\mathbf{a}_t^{\mathrm{Ego}}
=
\left[
\mathbf{d}_t^{c},
\mathbf{d}_t^{r},
\mathbf{q}_{t+1}^{r},
\mathbf{d}_t^{l},
\mathbf{q}_{t+1}^{l}
\right]
\in \mathbb{R}^{57}.
\label{eq:ego_action}
\end{equation}
The three 9D motion blocks and two 15D fingertip blocks contribute $9+9+15+9+15=57$ dimensions. Relative motion captures where the camera and hands move; endpoint fingertip coordinates capture hand configuration. Positions use metres, and 6D rotation entries are dimensionless.

\subsection{Validity filtering and model-ready export}
\label{app:processing_export}

Ego retains synchronization flags, detection provenance, hand-validity masks, supporting views, and reprojection residuals. An exported frame requires synchronized images and VIO, valid estimates for both hands, and finite pose and joint values. Consecutive retained frames form an action only when their timestamp gap is at most 100\,ms; larger gaps split the sequence into separate valid segments. The native six-view export is retained, and camera 2 supplies the main-view video used by the Ego adapter.

Converted episodes store video, transition conditions, timestamps, and source metadata. Adapter-specific checks cover decoded-frame counts, action dimensions, and temporal correspondence. Flexiv uses recorded action-validity flags, Finger bounds synchronization error, and Ego applies the reconstruction checks above. Training windows are formed from the converted sequences using the selected view layout and action representation. Normalization statistics are computed from the training split and reused for evaluation; source timestamps and available validity information are retained for tracing the selected segments.

%% file: appendix/appendix_training.tex
\section{World-Model Adaptation and Training}
\label{app:training_details}

\subsection{Model interfaces and optimization}

We adapt Cosmos Nano, Cosmos Edge, GigaWorld, and DreamDojo-2B to the observations and action representations in Appendix~\ref{app:platform_adapters}. Both Cosmos models receive numerical actions, normalized per task using the training-set 1st and 99th percentiles, clipped to $[-1,1]$, and padded to 64 channels with a mask retaining the original dimension. GigaWorld renders platform-specific motion into control videos, using control statistics estimated from the same selected training episodes. DreamDojo-2B receives numerical actions through its native action-conditioning interface. These interfaces retain each model's native generative objective.

For the multi-task comparison, each training window contains 33 consecutive frames and 32 transition conditions, with frame and window strides of one. The first image and subsequent actions condition prediction of the remaining frames. For GigaWorld, the first image initializes short-term latent history, while the middle- and long-term history slots are zero in these training windows. Future reference images supply prediction targets.

\subsection{Platform-specific multi-task training}
\label{app:mixed_training}

We adapt each model separately to each collection platform, pooling play episodes from the selected tasks on that platform. The data adapters in Appendix~\ref{app:platform_adapters} form synchronized video--action sequences while preserving the platform's camera configuration and action semantics. Training clips are sampled within individual source episodes and valid continuous segments, including those retained by the Ego reconstruction pipeline.

Models compared on the same platform use the same selected training episodes and optimizer-update count. The Cosmos and GigaWorld runs use eight NVIDIA RTX PRO 6000 GPUs, except for UMI Single, which uses eight NVIDIA GeForce RTX 5090 GPUs. The held-out evaluation protocol is described in Appendix~\ref{app:experimental_setup}.

\paragraph{DreamDojo adaptation.}
We initialize DreamDojo-2B from its released pretrained weights~\citep{gao2026dreamdojo} and post-train it separately on each platform. The adapter inserts the platform's action coordinates into the native action input while preserving their ordering, normalization, and motion semantics. Camera layouts and reference-frame preprocessing match the other models. Training uses 33-frame windows, a global batch of eight, and the same platform-specific epoch budgets, with DreamDojo's native optimizer configuration. Evaluation uses the final exponential-moving-average weights at the prescribed budget. Autoregressive generation starts from the initial reference image and conditions later segments on generated observations. Evaluation and Long rollout use the same held-out trajectories and frozen evaluators as the other baselines.

\subsection{Matched-budget play-data comparison}
\label{app:play_comparison_protocol}

For the controlled comparison in Section~\ref{sec:play_data_effect}, each data source supplies 100 training episodes. Within each comparison, we sort episodes by length, pair them by rank, and select a seeded random contiguous crop from each episode with the shorter paired length. We adjust the common crop lengths to make the dense-window count divisible by the global batch size of eight. Each window contains 33 frames and 32 transitions, with frame and window strides of one. Every retained window is used exactly once per epoch for five epochs. Both conditions therefore have identical retained-frame, transition, and window counts, cumulative frame exposure, and optimizer-update counts, verified from the completed training runs.

Both conditions start from the same pretrained Cosmos Edge weights with fresh optimizers and use the same optimized modules, optimizer settings, and learning-rate schedule. A shared action normalizer is fitted to the pooled matched training crops and applied to both conditions. We evaluate the final checkpoints on the same held-out trajectories.

Evaluation follows the paired protocol in Appendix~\ref{app:experimental_setup}. Both data conditions use 20 denoising steps, guidance 1, and inference seed 42. Scores use equal task weights, and Table~\ref{tab:play_data_results} summarizes the Evaluation results.
\FloatBarrier

%% file: appendix/appendix_evaluation.tex
\section{Evaluation Implementation and Validation}
\label{app:evaluation_details}
\label{app:experimental_details}

\subsection{Paired inputs, coverage, and aggregation}
\label{app:experimental_setup}

We evaluate generated and reference videos from the same held-out source episode under matched recorded actions, timestamps, and camera layouts. Generation starts from the initial real observation, with subsequent visual history supplied by generated frames. Compared predictions use the same frozen evaluators and preprocessing. Each exported pair contains lossless 8-bit RGB arrays with identical dimensions. The evaluation records bind these arrays to the source episode, model checkpoint, and evaluator configuration through file and frame checksums. Across world models evaluated on the same task, source identifiers, frame counts, frame rates, image shapes, and reference-frame hashes agree.

The evaluation spans ten interaction categories and nine collection platforms. Cosmos Nano, Cosmos Edge, and DreamDojo-2B cover all selected tasks. GigaWorld covers the non-Ego subset because its official interface lacks an adapter for Ego camera and hand motion. Each task contributes 20 Evaluation and five Long rollout trajectories for visual and progress metrics. Gripper Evaluation IDM scores use a common subset excluding evaluator-validation records, as detailed in Appendix~\ref{app:idm_validation}. Table~\ref{tab:world_model_results} reports each model's Evaluation coverage, while Table~\ref{tab:world_model_full_results} compares all four models on identical task support. Position, rotation, and gripper aggregates use the same non-Ego task set for all models. Ego camera, wrist, and fingertip errors are reported separately in Table~\ref{tab:ego_idm_results}.

For MAE, MSE, PSNR, SSIM, action consistency, and progress consistency, we first obtain one score per trajectory, then average trajectories equally within each task. Overall world-model comparisons average task means within interaction categories, followed by equal category averaging. Platform summaries and the play-data comparison instead average tasks equally within their respective task sets. Frame FID and FVD are computed from pooled samples within each task and split before applying the same task or category weights. Frame and clip sampling is matched across compared conditions. Evaluation and Long rollout remain separate throughout aggregation.

For per-trajectory metrics, 95\% confidence intervals use 10,000 paired bootstrap resamples with NumPy's \texttt{default\_rng(42)}. Within each fixed task, trajectory indices are sampled with replacement and shared across compared models or data conditions; the aggregation weights specified above remain unchanged. Differences are computed within each resample. These exploratory intervals describe trajectory-sampling uncertainty for the evaluated tasks and checkpoints, rather than variation across training seeds or a wider task population, and are not adjusted for multiple comparisons. Platform-specific training is described in Appendix~\ref{app:mixed_training}.

\FloatBarrier

\subsection{Visual metrics and reproducible settings}
\label{app:visual_metrics}

\paragraph{Pixel and structural metrics.}
MAE and MSE are averaged over all pixels, RGB channels, and frames of each trajectory after scaling RGB values to $[0,1]$. PSNR uses the trajectory-level MSE and a unit data range, equivalently a range of 255 on the original 8-bit arrays; it is not an average of frame-level PSNR values. Exactly zero MSE gives infinite PSNR. SSIM uses \texttt{scikit-image}'s structural-similarity implementation with a $7\times7$ uniform window, sample covariance normalization, $K_1=0.01$, $K_2=0.03$, and data range 255. It is evaluated separately over RGB channels and averaged over channels and frames. The complete model canvas and initial conditioning frame are retained, with no additional cropping or temporal resampling.

\paragraph{Frame FID.}
Frame FID~\citep{heusel2017gans} uses 2,048-dimensional InceptionV3 pool features from \texttt{torch-fidelity}, with its standard image resizing and normalization. Every frame contributes, using batches of 32. TorchMetrics accumulates first and second feature moments in double precision and computes the Fr\'echet distance between the reference and generated frame distributions within each task and split.

\paragraph{FVD (R3D-18).}
We extract 512-dimensional features from Kinetics-400-pretrained R3D-18 with its classification layer removed. Clips contain 16 consecutive frames at the native video frame rate and start every eight frames; a final window ending at the last frame is appended when needed. All eligible clips are used, without random subsampling. Clips never cross episode or reconstruction-segment boundaries. Segments shorter than 16 frames are excluded from FVD without padding, and a task-level estimate requires at least two clips per video source.

For feature extraction, RGB values are scaled to $[0,1]$, spatially resized to $112\times112$ using trilinear interpolation with \texttt{align\_corners=False}, and normalized with the Kinetics weight-specific channel means and standard deviations. The temporal length remains 16 and the batch size is eight. The Fr\'echet distance uses double-precision features, unbiased sample covariances, and SciPy's matrix square root. A $10^{-6}$ diagonal offset is used only if the covariance-product square root is nonfinite. We name this metric FVD (R3D-18) because values obtained with a different video backbone are not directly comparable.

\input{appendix/appendix_idm}
\input{appendix/appendix_robometer}
\input{appendix/long_horizon_protocol}

%% file: appendix/appendix_idm.tex
\subsection{Inverse Dynamics Evaluation Details}
\label{app:idm_evaluation}

\subsubsection{Platform-specific IDM training}
Each platform-specific inverse dynamics model (IDM) is trained on paired visual observations and corresponding motion labels. Supervision comes from robot or device records for physical collection, environment states for simulation, and VIO and hand reconstruction for Ego. The deterministic regression models use a frozen SigLIP2 visual encoder with trainable projection, fusion, and motion-prediction heads. Finger and Gripper instead use GR00T-based sequence predictors supervised on short action sequences.

After training, each evaluator is frozen and applied independently to generated and reference videos. All world models evaluated on a platform share the same evaluator, preprocessing, motion representation, and temporal windows.

\subsubsection{Visual inputs and motion labels}
Given images at the start and end of a temporal window, the IDM estimates the intervening motion and gripper or hand configuration. Neither supplied world-model actions nor recorded motion labels are inputs to this scoring pass.

ALOHA and Astribot use one front/left-eye view and two wrist views per endpoint; Tianji uses both eye and both wrist views. Flexiv and Gripper use two wrist views, Finger uses two head and two wrist views, and UMI Single uses its single wrist view. Ego uses the full image and detected left/right hand crops at two distinct endpoints, repeated according to the E0 input layout. The adapter removes only documented model padding before applying the evaluator's camera extraction and preprocessing, identically for generated and reference frames.

For platform $d$, the paired predictions and their component discrepancies are
\begin{equation}
\begin{aligned}
\hat z_{t,\Delta}^{\,v}
&= f_{\phi_d}\!\left(O_t^{\,v},O_{t+\Delta}^{\,v}\right),
\qquad v\in\{\mathrm{real},\mathrm{gen}\},\\
e_{t,\Delta}^{(c)}
&= d_c\!\left(\hat z_{t,\Delta}^{\,\mathrm{gen}},\hat z_{t,\Delta}^{\,\mathrm{real}}\right).
\end{aligned}
\label{eq:idm_prediction}
\end{equation}
Here, $O_t^{\,v}$ denotes the selected camera observations, and $\hat z_{t,\Delta}^{\,v}$ contains the inferred motion and endpoint state for temporal gap $\Delta$. The observation combination and temporal gap follow the device-specific input and sampling protocol. The superscript $\mathrm{real}$ denotes the ground-truth video. The component distance $d_c$ compares the corresponding position, rotation, or gripper predictions, as defined below. Both predictions use matched windows of the same execution.

For direct pose predictors, $\hat{z}$ contains relative translation, 6D rotation, and an endpoint gripper value for each effector. Finger and Gripper predict 12 relative actions, which are composed into an endpoint pose before comparison. Their stochastic inference uses the same deterministic per-episode and per-batch seed for the generated and reference inputs, with a fixed batch size of eight. Both video sources are therefore compared using the same endpoint representation, independently of the world model's native control dimensions.

Robot pose labels are obtained either directly from recorded states or reconstructed from joint states using fixed forward kinematics. Depending on the device version, gripper labels are derived from either state feedback or control commands. For Ego data, camera and hand-motion labels are obtained from VIO and hand reconstruction, together with validity masks from the source estimators. Normalization statistics are computed exclusively from the IDM training data, and predictions are converted back to the corresponding physical units or predefined scales before evaluation. Labels from different sources are not assumed to have equal measurement accuracy.

For simulation, the 25 Hz source timeline is sampled at 15 Hz using the nearest recorded timestamps, with an eight-frame endpoint gap and four-frame stride. Both endpoints contain head, left-wrist, and right-wrist views. The 20D output concatenates each arm's relative link-6 pose and endpoint gripper state; gripper discrepancies use the frozen training-range normalization. The same 50 trajectories per model are scored as in the video and progress evaluations, with matching source pixels verified at the sampled GT endpoints.

\subsubsection{Action-consistency metrics}
For each matched temporal window, let $\hat{\mathbf{p}}^{\,v}$, $\hat{R}^{\,v}$, and $\hat{g}^{\,v}$ denote the position, rotation, and gripper components of the IDM output for video source $v\in\{\mathrm{real},\mathrm{gen}\}$. We separately measure their discrepancies, with lower values indicating greater action consistency:

\begin{equation}
\begin{aligned}
e_{\mathrm{pos}}
&=
\left\|
\hat{\mathbf{p}}^{\,\mathrm{gen}}-\hat{\mathbf{p}}^{\,\mathrm{real}}
\right\|_2,
\\[3pt]
e_{\mathrm{rot}}
&=
\arccos
\left(
\operatorname{clip}
\left[
\frac{
\operatorname{Tr}\!\left((\hat{R}^{\,\mathrm{gen}})^{\top}\hat{R}^{\,\mathrm{real}}\right)-1
}{2},
-1,
1
\right]
\right),
\\[3pt]
e_{\mathrm{grip}}
&=
\left|\hat{g}^{\,\mathrm{gen}}-\hat{g}^{\,\mathrm{real}}\right|.
\end{aligned}
\label{eq:idm_errors}
\end{equation}

Both predictions describe motion over the same temporal window in the same reference coordinate system. Position discrepancies are reported in millimeters, while rotation discrepancies are converted from the $\mathrm{SO}(3)$ geodesic angle to degrees. When rotation is predicted using a 6D representation, both predictions are first decoded into valid rotation matrices before comparison.

The native gripper discrepancy in Equation~\ref{eq:idm_errors} is divided by the corresponding effector's frozen training range, $q_{99}-q_{01}$, before aggregation. The reported normalized value is dimensionless and is not an open/close classification error rate. For Ego, camera and wrist pose discrepancies are computed separately; fingertip error is the mean Euclidean distance over the five predicted fingertip positions in the endpoint wrist frame, reported separately for each hand.

\subsubsection{Temporal sampling and aggregation}
We sample complete windows within each valid source segment using fixed platform-specific gaps and strides, identically for generated and reference videos. Component discrepancies are averaged over corresponding effectors and valid windows to obtain one score per trajectory; the task and category weights then follow Appendix~\ref{app:experimental_setup}. Thus longer trajectories do not receive greater weight simply because they contain more windows. Ego components remain separate from the robot/tool aggregates.

\subsubsection{Independent accuracy and sensitivity validation}
\label{app:idm_validation}

We evaluate the frozen IDMs against source motion labels on held-out reference-video captures. Source identifiers and available content hashes are checked against evaluator training and checkpoint-selection records. UMI and the simulator use reserved Long rollout captures because their original Evaluation recordings participated in evaluator development. Ego retains camera, wrist, and fingertip labels from the source reconstruction pipeline. This retrospective validation uses the existing evaluator weights and preprocessing.

Table~\ref{tab:idm_accuracy} reports motion-recovery errors and capture-bootstrap intervals. We average valid windows within each capture, captures within each task, and tasks within each platform. The 20,000 bootstrap resamples preserve this hierarchy and quantify capture-sampling uncertainty for the evaluated checkpoints. Ego components share the same captures and validity masks.

\input{appendix/idm_validation_accuracy}

We also compare position errors with a zero-motion baseline and test sensitivity to motion differences. For each capture, a fixed seed selects up to 128 pairs of windows with no shared frames. We compare distances between their IDM predictions with distances between their motion labels. Spearman correlations are computed within captures and averaged over captures and tasks. All eight non-Ego platforms outperform zero motion, with distance correlations of 0.762--0.942 (Table~\ref{tab:idm_sensitivity}). Ego camera and wrist correlations are 0.274 and 0.656, respectively, indicating platform-dependent sensitivity. These reference-video checks establish the scope of motion recovery under the available labels. Generated-video artifacts and fine-grained contact dynamics require additional validation.

\input{appendix/idm_validation_sensitivity}

\paragraph{Gripper evaluation support.}
Forty Gripper Evaluation captures had been used for IDM internal validation. We exclude them from the independent accuracy cohort and from the world-model action-consistency comparison. All four world models are scored on the same remaining 120 captures, with 15 per task. Their source identifiers, reference-frame hashes, temporal windows, evaluator weights, and normalization agree. Re-aggregation of the saved trajectory scores preserves all four models' position, rotation, and gripper rankings. Visual and progress metrics use the original Evaluation support. The Long rollout support is disjoint from the excluded records. Task and category weights follow Appendix~\ref{app:experimental_setup}.

%% file: appendix/idm_validation_accuracy.tex
\begin{table}[t]
\centering
\caption{\textbf{Accuracy of frozen inverse dynamics evaluators.} Predictions from reference videos are compared with source motion labels on held-out capture cohorts. Values are task means with 95\% trajectory-bootstrap confidence intervals.}
\label{tab:idm_accuracy}
\begingroup\small
\setlength{\tabcolsep}{3.5pt}\renewcommand{\arraystretch}{1.12}
\begin{tabular*}{\linewidth}{@{\extracolsep{\fill}}lrrrr@{}}
\toprule
Platform / component & Captures & Position (mm) & Rotation ($^\circ$) & \shortstack{Gripper\\($\times100$)} \\
\midrule
ALOHA & 280 & \shortstack{20.22\\[-1pt]{\scriptsize [19.74, 20.72]}} & \shortstack{5.98\\[-1pt]{\scriptsize [5.84, 6.12]}} & \shortstack{1.33\\[-1pt]{\scriptsize [1.28, 1.38]}} \\[3pt]
Astribot & 360 & \shortstack{17.78\\[-1pt]{\scriptsize [17.44, 18.13]}} & \shortstack{2.24\\[-1pt]{\scriptsize [2.17, 2.31]}} & \shortstack{1.41\\[-1pt]{\scriptsize [1.36, 1.45]}} \\[3pt]
Tianji & 400 & \shortstack{10.81\\[-1pt]{\scriptsize [10.56, 11.05]}} & \shortstack{2.84\\[-1pt]{\scriptsize [2.76, 2.91]}} & \shortstack{1.87\\[-1pt]{\scriptsize [1.79, 1.96]}} \\[3pt]
Flexiv & 80 & \shortstack{17.41\\[-1pt]{\scriptsize [16.79, 18.04]}} & \shortstack{3.00\\[-1pt]{\scriptsize [2.86, 3.15]}} & \shortstack{4.03\\[-1pt]{\scriptsize [3.71, 4.36]}} \\[3pt]
Gripper & 120 & \shortstack{19.24\\[-1pt]{\scriptsize [18.65, 19.83]}} & \shortstack{2.19\\[-1pt]{\scriptsize [2.15, 2.24]}} & \shortstack{2.96\\[-1pt]{\scriptsize [2.83, 3.10]}} \\[3pt]
Finger & 80 & \shortstack{11.08\\[-1pt]{\scriptsize [10.61, 11.57]}} & \shortstack{2.81\\[-1pt]{\scriptsize [2.71, 2.92]}} & \shortstack{3.67\\[-1pt]{\scriptsize [3.36, 4.01]}} \\[3pt]
UMI Single$^{*}$ & 20 & \shortstack{13.75\\[-1pt]{\scriptsize [12.52, 15.16]}} & \shortstack{2.08\\[-1pt]{\scriptsize [1.94, 2.22]}} & \shortstack{1.78\\[-1pt]{\scriptsize [1.72, 1.84]}} \\[3pt]
ARX (sim.)$^{*}$ & 20 & \shortstack{20.98\\[-1pt]{\scriptsize [19.00, 22.91]}} & \shortstack{7.99\\[-1pt]{\scriptsize [7.17, 8.87]}} & \shortstack{2.69\\[-1pt]{\scriptsize [2.45, 2.96]}} \\[3pt]
\midrule
\multicolumn{5}{@{}l}{\textit{Ego reconstruction-reference accuracy}} \\[2pt]
Camera & 120 & \shortstack{18.60\\[-1pt]{\scriptsize [17.37, 19.87]}} & \shortstack{1.93\\[-1pt]{\scriptsize [1.84, 2.02]}} & -- \\[3pt]
Wrists & 120 & \shortstack{33.15\\[-1pt]{\scriptsize [32.30, 34.00]}} & \shortstack{8.61\\[-1pt]{\scriptsize [8.37, 8.87]}} & -- \\[3pt]
Fingertips & 120 & \shortstack{9.67\\[-1pt]{\scriptsize [9.42, 9.94]}} & -- & -- \\[3pt]
\bottomrule
\end{tabular*}
\vspace{3pt}
\begin{minipage}{\linewidth}\footnotesize
Errors are averaged within captures and then equally across captures and tasks. Intervals use 20,000 capture resamples within fixed tasks. Gripper errors use frozen training-range normalization, multiplied by 100. $^{*}$UMI and ARX use reserved Long rollout captures. Ego components share the same recordings and retain source validity masks. Different platforms use different temporal windows and label sources.
\end{minipage}
\endgroup
\end{table}

%% file: appendix/idm_validation_sensitivity.tex
\begin{table}[t]\centering
\caption{\textbf{Motion sensitivity on reference videos.} Paired controls use the same captures and windows. Pair diagnostics compare IDM-inferred motion distances with source-label distances between disjoint windows within a capture.}
\label{tab:idm_sensitivity}
\begingroup\small\setlength{\tabcolsep}{3pt}\renewcommand{\arraystretch}{1.12}
\begin{tabular*}{\linewidth}{@{\extracolsep{\fill}}lrrrrr@{}}
\toprule
 & \multicolumn{3}{c}{Position error (mm)} & \multicolumn{2}{c}{Motion-distance diagnostic} \\
\cmidrule(lr){2-4}\cmidrule(l){5-6}
Platform / component & IDM & Zero motion & Paired difference & Spearman $\rho$ & MAE (mm) \\
\midrule
ALOHA & 20.22 & 46.52 & \shortstack{-26.30\\[-1pt]{\scriptsize [-27.22, -25.38]}} & \shortstack{0.910\\[-1pt]{\scriptsize [0.904, 0.916]}} & \shortstack{15.07\\[-1pt]{\scriptsize [14.59, 15.58]}} \\[3pt]
Astribot & 17.78 & 36.58 & \shortstack{-18.80\\[-1pt]{\scriptsize [-19.28, -18.32]}} & \shortstack{0.855\\[-1pt]{\scriptsize [0.848, 0.862]}} & \shortstack{11.98\\[-1pt]{\scriptsize [11.66, 12.32]}} \\[3pt]
Tianji & 10.81 & 23.45 & \shortstack{-12.64\\[-1pt]{\scriptsize [-13.04, -12.24]}} & \shortstack{0.882\\[-1pt]{\scriptsize [0.872, 0.891]}} & \shortstack{8.03\\[-1pt]{\scriptsize [7.79, 8.26]}} \\[3pt]
Flexiv & 17.41 & 30.99 & \shortstack{-13.58\\[-1pt]{\scriptsize [-14.42, -12.75]}} & \shortstack{0.869\\[-1pt]{\scriptsize [0.854, 0.884]}} & \shortstack{13.05\\[-1pt]{\scriptsize [12.32, 13.79]}} \\[3pt]
Gripper & 19.24 & 53.35 & \shortstack{-34.11\\[-1pt]{\scriptsize [-35.25, -32.99]}} & \shortstack{0.932\\[-1pt]{\scriptsize [0.926, 0.938]}} & \shortstack{14.46\\[-1pt]{\scriptsize [13.77, 15.15]}} \\[3pt]
Finger & 11.08 & 27.61 & \shortstack{-16.54\\[-1pt]{\scriptsize [-17.86, -15.36]}} & \shortstack{0.942\\[-1pt]{\scriptsize [0.936, 0.947]}} & \shortstack{8.16\\[-1pt]{\scriptsize [7.75, 8.60]}} \\[3pt]
UMI Single$^{*}$ & 13.75 & 34.58 & \shortstack{-20.84\\[-1pt]{\scriptsize [-21.90, -19.78]}} & \shortstack{0.871\\[-1pt]{\scriptsize [0.854, 0.888]}} & \shortstack{12.09\\[-1pt]{\scriptsize [10.17, 14.31]}} \\[3pt]
ARX (sim.)$^{*}$ & 20.98 & 36.25 & \shortstack{-15.27\\[-1pt]{\scriptsize [-17.51, -13.14]}} & \shortstack{0.762\\[-1pt]{\scriptsize [0.706, 0.812]}} & \shortstack{11.92\\[-1pt]{\scriptsize [10.78, 13.10]}} \\[3pt]
Ego camera & 18.60 & 34.48 & \shortstack{-15.88\\[-1pt]{\scriptsize [-18.05, -13.78]}} & \shortstack{0.274\\[-1pt]{\scriptsize [0.250, 0.298]}} & \shortstack{17.19\\[-1pt]{\scriptsize [15.73, 18.78]}} \\[3pt]
Ego wrists & 33.15 & 55.72 & \shortstack{-22.56\\[-1pt]{\scriptsize [-24.91, -20.30]}} & \shortstack{0.656\\[-1pt]{\scriptsize [0.639, 0.672]}} & \shortstack{29.13\\[-1pt]{\scriptsize [27.86, 30.38]}} \\[3pt]
\bottomrule\end{tabular*}
\vspace{3pt}\begin{minipage}{\linewidth}\footnotesize
The paired difference is IDM minus zero-motion error, with a 95\% capture-bootstrap interval. At most 128 window pairs are sampled per capture using a fixed seed and indices only; windows share no frames. Spearman correlations are computed within captures, then averaged over captures and tasks; undefined correlations remain missing and their valid counts are retained in the machine-readable results. Pair-distance MAE and its confidence interval retain the original motion units. $^{*}$Reserved long-rollout cohorts. These diagnostics characterize motion discrimination on reference videos.
\end{minipage}\endgroup\end{table}

%% file: appendix/appendix_robometer.tex
\subsection{Robometer Task-Progress Evaluation Details}
\label{app:robometer_evaluation}

\subsubsection{Evaluation objective and inputs}
Robometer~\citep{liang2026robometer} measures whether generated videos reproduce the advancement, stagnation, and regression estimated from the corresponding real execution. The same fixed evaluator scores both videos independently under the paired-input protocol in Appendix~\ref{app:experimental_setup}. The task description remains unchanged across successful, failed, and partially completed executions. The resulting score measures progress consistency, not task success; the evaluator's separate success probability is stored independently and is not evidence of real-world policy success.

We use Robometer-4B with the same prompt template for real and generated videos. Both retain the full input canvas, including the world model's camera layout for multi-view inputs.

\subsubsection{History sampling and progress estimation}
Progress is evaluated every two seconds, with both the beginning and end of each continuous trajectory explicitly included. At each endpoint frame $i$, the history contains $\min(8,i+1)$ uniformly spaced indices from 0 to $i$, rounded to the nearest frame. Robometer's prediction for the final sampled frame is taken as the current progress estimate, using no frames after that timestamp.

At timestamps $t_0,\ldots,t_K$, the real and generated progress estimates are
\begin{equation}
p_j=R_\psi\!\left(V_{\leq t_j}^{\mathrm{real}},g\right),
\qquad
\hat p_j=R_\psi\!\left(V_{\leq t_j}^{\mathrm{gen}},g\right).
\label{eq:robometer_progress}
\end{equation}
The evaluator $R_{\psi}$ includes both the history-sampling procedure and endpoint progress estimation described above, conditioned on the task description $g$. Progress values lie in $[0,1]$.

The two progress curves are compared at corresponding physical timestamps without dynamic time warping. This preserves discrepancies caused by generated executions progressing too quickly, too slowly, or becoming stalled.

\subsubsection{Time-weighted error and similarity}
For trajectories with positive duration, Equation~\ref{eq:progress_similarity} applies trapezoidal integration to the pointwise discrepancies $e_j=|p_j-\hat p_j|$. Each interval contributes its duration multiplied by the mean discrepancy at its two endpoints. Dividing the accumulated error by $t_K-t_0$ gives the time-averaged error $E_{\mathrm{prog}}$, which is converted to similarity as $S_{\mathrm{prog}}=100(1-E_{\mathrm{prog}})$.

Time weighting ensures that intervals contribute according to their actual duration, preventing a final interval shorter than two seconds from receiving the same weight as a full sampling interval. Lower $E_{\mathrm{prog}}$ and higher $S_{\mathrm{prog}}$ indicate greater agreement between real and generated progress trajectories, with $S_{\mathrm{prog}} \in [0,100]$.

If a source recording contains reconstruction gaps, each valid continuous segment is scored with its own causal history. Segment errors are weighted by their elapsed duration to obtain one source-recording score; no interval is integrated across a gap. The resulting scores follow the aggregation weights in Appendix~\ref{app:experimental_setup}; uninterrupted trajectories are used for the long-horizon comparison in Appendix~\ref{app:long_horizon_protocol}.

\subsubsection{Human validation of progress-consistency rankings}
\label{app:progress_validation}

We sample two trajectories per task across the evaluated platforms and interaction categories, independently of automatic scores, yielding 52 paired comparisons. Each comparison pairs predictions from two of Cosmos Nano, Cosmos Edge, and GigaWorld for the same source episode and reference video. On non-Ego platforms, the three model pairs are balanced across the sampled tasks. Ego comparisons use Cosmos Nano and Cosmos Edge, yielding 20 Nano--Edge, 16 Nano--GigaWorld, and 16 Edge--GigaWorld comparisons overall. Model identities are hidden behind A/B labels, with the same presentation order and A/B assignments used by all three annotators. They independently judge which prediction better matches the reference video's timing of task advancement, stalls, failures, and recovery, with responses A, B, or tie. The automatic ranking uses the progress-consistency score defined in Equation~\ref{eq:progress_similarity}.

The majority vote yields 37 decisive preferences and 15 ties. The metric agrees with 35 of the 37 decisive preferences (94.6\%). A 95\% task-cluster bootstrap interval is [86.8\%, 100\%], using 10,000 resamples that retain each task's trajectories and all three annotators' votes together. This interval is conditional on the sampled comparisons and annotators. Table~\ref{tab:progress_human_validation} reports both decisive and tied judgments.

\begin{table}[!htbp]
\centering
\caption{Agreement between progress-consistency rankings and human judgments. Each annotator rates all 52 comparisons. Agreement is computed over decisive A/B preferences.}
\label{tab:progress_human_validation}
\small
\setlength{\tabcolsep}{6pt}
\begin{tabular*}{\linewidth}{@{\extracolsep{\fill}}lrrrr@{}}
\toprule
Judgment & Decisive & Ties & Agreements & Agreement rate \\
\midrule
Annotator 1 & 37 & 15 & 33/37 & 89.2\% \\
Annotator 2 & 44 & 8 & 40/44 & 90.9\% \\
Annotator 3 & 45 & 7 & 40/45 & 88.9\% \\
\midrule
Majority vote & 37 & 15 & 35/37 & 94.6\% \\
\bottomrule
\end{tabular*}
\end{table}

Across the A/B/tie judgments, Fleiss' $\kappa$ is 0.496. Pairwise exact agreement is 75.0\%, 73.1\%, and 55.8\%, and all three annotators agree on 27 of 52 comparisons. The two disagreements with a decisive human majority have automatic score gaps of 0.19 and 1.28 points. Six majority-tie cases have score gaps of at least three points. Together, these results support relative progress-consistency ranking on decisive cases and identify uncertainty around ties. Absolute progress accuracy and task success are separate evaluation targets.

%% file: appendix/long_horizon_protocol.tex
\subsection{Three-stage long-horizon stability}
\label{app:long_horizon_protocol}

\paragraph{Temporal partition and prediction continuity.}
For a continuous trajectory with $N$ frames at frame rate $f$, we use elapsed timestamps $t_i=i/f$ and duration $T=(N-1)/f$. The three intervals are $[0,T/3)$, $[T/3,2T/3)$, and $[2T/3,T]$. Each frame belongs to exactly one interval. All stages come from the original autoregressive prediction; the partition introduces no additional reference frames, generation resets, or changes to the supplied actions. The initial conditioning frame remains included, consistently with the whole-trajectory protocol. Stage position is relative to each trajectory's duration, not a shared absolute timestamp.

\paragraph{Video fidelity.}
We recompute MAE, MSE, PSNR, and SSIM within each stage using the inputs and metric settings in Appendix~\ref{app:visual_metrics}. PSNR is computed from the MSE over the entire stage, rather than by averaging frame-level PSNR. Streaming reductions use double precision and are checked against the saved whole-trajectory scores. Frame FID and FVD remain distributional measures in the whole-trajectory tables; they are not treated as per-trajectory stability scores from three short clips.

\paragraph{Motion consistency.}
The original IDM predictions and valid windows are reused. A window is assigned to the stage containing its physical midpoint, retaining the evaluator's original gap and stride. Windows may straddle an artificial third boundary, but never a source discontinuity. Each stage averages valid-window component errors using the original effector aggregation. Simulation's 15\,Hz evaluator indices are mapped through the saved native-frame indices to the 25\,Hz video timeline. Position, rotation, and gripper discrepancies retain their respective units; their degradation values are not pooled into one motion score.

\paragraph{Progress consistency.}
Let $e(t)$ be the piecewise-linear interpolation of the saved absolute progress discrepancies $e_j=|p_j-\hat p_j|$. The stage score is
\begin{equation}
S_{\mathrm{prog}}^{(k)}
=100\left[1-\frac{3}{T}\int_{(k-1)T/3}^{kT/3} e(t)\,dt\right],
\qquad k\in\{1,2,3\}.
\label{eq:progress_thirds}
\end{equation}
We insert boundary values by linear interpolation of $e_j$ and integrate using the trapezoidal rule. This preserves the original whole-trajectory score exactly as the mean of the three stage scores. Each saved progress estimate uses the prefix from the original continuous trajectory start; progress is neither re-estimated from a cropped third nor renormalized within a stage.

\paragraph{Aggregation and uncertainty.}
We compute $D_m$ for each source trajectory in the uninterrupted Long rollout subset shared by Cosmos Nano, Cosmos Edge, GigaWorld, and DreamDojo-2B in Figure~\ref{fig:long_horizon_stability}. Aggregation and paired bootstrapping follow Appendix~\ref{app:experimental_setup}, with each trajectory resampled together with all its stages. Overall results use equal category weights, while platform summaries average tasks equally within the platform. Whole-trajectory Long rollout comparisons appear in Table~\ref{tab:world_model_full_results}.

\paragraph{Interpretation.}
A positive $D_m$ indicates poorer late-stage agreement; a negative value indicates improvement. Both stage scores and degradation must be considered: uniformly poor predictions may have little degradation, and task stages may differ in difficulty. The middle-stage score exposes nonmonotonic changes that the endpoint difference alone may conceal. The metric characterizes temporal changes under the fixed evaluators, rather than isolating accumulated state drift or directly measuring physical correctness. In particular, IDM degradation tracks changes in local motion disagreement, not integrated pose error.

%% file: appendix/appendix_results.tex
\begingroup
\raggedbottom
\setlength{\intextsep}{9pt}
\setlength{\textfloatsep}{9pt}
\section{Additional World-Model Results and Ablations}
\label{app:wm_diagnosis}

\subsection{World-model prediction results}
\label{app:prediction_results}

Table~\ref{tab:world_model_full_results} complements the main results in Table~\ref{tab:world_model_results} with Evaluation and whole-trajectory Long rollout scores on the task set shared by all four models. All metric families use identical task coverage and equal category weights, following Appendix~\ref{app:experimental_setup}.

\input{appendix/mixed_full_results}

\paragraph{Progress-score uncertainty.}
Table~\ref{tab:mixed_progress_ci} reports paired progress differences using the bootstrap protocol in Appendix~\ref{app:experimental_setup}. Nano--Edge includes Ego; comparisons with GigaWorld use the shared non-Ego task set. The Evaluation interval supports higher progress consistency for Nano than Edge, whereas the Long rollout intervals do not establish a reliable Nano--Edge or Edge--GigaWorld ordering.

\input{appendix/mixed_progress_uncertainty}

\paragraph{Platform-level results.}
Tables~\ref{tab:device_evaluation} and~\ref{tab:device_long_rollout} report all metrics with equal task weights within each platform. Platforms contain different tasks, so these summaries characterize performance under each platform's task distribution. On ALOHA Evaluation, Cosmos Edge has higher PSNR than Cosmos Nano, while Cosmos Nano has higher progress consistency. On Flexiv Long rollout, GigaWorld leads in progress and gripper consistency, while DreamDojo-2B has the lowest FVD, position error, and rotation error. On Astribot, DreamDojo-2B leads in FVD and progress on both splits, while Cosmos Edge has lower position and rotation errors. These differences support retaining visual, motion, and progress measurements separately.

Ego camera, wrist, and fingertip discrepancies are reported separately in Table~\ref{tab:ego_idm_results}, since their motion representations differ from robot or tool motion.

\input{appendix/mixed_device_results}

\input{appendix/ego_idm_results}

\input{appendix/long_horizon_full_results}
\FloatBarrier
\endgroup

%% file: appendix/mixed_full_results.tex
\begin{table}[H]
\centering
\caption{World-model prediction on shared tasks. Evaluation and Long rollout results use the same non-Ego task set for all models. Frame FID and FVD are computed within each task before aggregation.}
\label{tab:world_model_full_results}
\begingroup
\scriptsize
\setlength{\tabcolsep}{2pt}
\renewcommand{\arraystretch}{1.2}
\begin{tabularx}{\linewidth}{@{}l*{10}{>{\centering\arraybackslash}X}@{}}
\toprule
& \multicolumn{6}{c}{Video quality} & \multicolumn{3}{c}{IDM discrepancy} & Progress \\
\cmidrule(lr){2-7}\cmidrule(lr){8-10}\cmidrule(l){11-11}
Model & MAE $\downarrow$ & MSE $\downarrow$ & \shortstack{PSNR $\uparrow$\\(dB)} & SSIM $\uparrow$ & \shortstack{Frame\\FID $\downarrow$} & \shortstack{FVD $\downarrow$\\(R3D-18)} & \shortstack{Position\\(mm) $\downarrow$} & \shortstack{Rotation\\(${}^\circ$) $\downarrow$} & \shortstack{Gripper\\(norm.) $\downarrow$} & \shortstack{Progress\\(0--100) $\uparrow$} \\
\midrule
\multicolumn{11}{@{}l}{\textit{Evaluation}} \\
Cosmos Nano & \textbf{0.0624} & \textbf{0.0161} & 18.39 & \textbf{0.6342} & \textbf{19.06} & \textbf{9.63} & \textbf{11.09} & \textbf{2.07} & 0.0189 & \textbf{92.27} \\
Cosmos Edge & 0.0629 & \textbf{0.0161} & \textbf{18.51} & 0.6341 & 23.18 & 12.28 & 11.43 & 2.09 & \textbf{0.0174} & 91.78 \\
GigaWorld & 0.0794 & 0.0217 & 17.10 & 0.5848 & 34.90 & 18.48 & 16.28 & 2.88 & 0.0239 & 89.23 \\
DreamDojo-2B & 0.0662 & 0.0175 & 18.05 & 0.6215 & 25.01 & 10.34 & 12.07 & 2.28 & 0.0200 & 92.20 \\
\midrule
\multicolumn{11}{@{}l}{\textit{Long rollout}} \\
Cosmos Nano & \textbf{0.0930} & \textbf{0.0281} & \textbf{15.97} & \textbf{0.5333} & \textbf{35.59} & \textbf{21.82} & \textbf{16.86} & \textbf{3.04} & 0.0343 & \textbf{87.35} \\
Cosmos Edge & 0.0950 & 0.0289 & 15.96 & 0.5308 & 41.31 & 26.72 & 17.15 & 3.08 & \textbf{0.0314} & 86.84 \\
GigaWorld & 0.1106 & 0.0348 & 15.16 & 0.4976 & 52.83 & 33.99 & 22.18 & 3.90 & 0.0364 & 85.98 \\
DreamDojo-2B & 0.0952 & 0.0290 & 15.92 & 0.5323 & 40.45 & 21.86 & 17.14 & 3.24 & 0.0341 & 87.27 \\
\bottomrule
\end{tabularx}
\par\smallskip
\begin{minipage}{\linewidth}
All ten categories receive equal weight. Gripper is normalized by the IDM training range. Bold marks the best mean at the displayed precision. Gripper Evaluation IDM uses the independent subset in Appendix~\ref{app:idm_validation}.
\end{minipage}
\endgroup
\end{table}

%% file: appendix/mixed_progress_uncertainty.tex
\begin{table}[H]
\centering\small
\caption{Paired progress-similarity differences (first model minus second) on the tasks shared by each pair. Brackets give exploratory 95\% intervals from within-task trajectory resampling with equal category weights.}
\label{tab:mixed_progress_ci}
\begin{tabular*}{\linewidth}{@{\extracolsep{\fill}}lcc@{}}
\toprule
Comparison & Evaluation & Long rollout \\
\midrule
Nano--Edge & $0.59\;[0.18, 1.03]$ & $0.63\;[-0.30, 1.49]$ \\
Nano--GigaWorld & $3.04\;[2.45, 3.63]$ & $1.37\;[0.29, 2.44]$ \\
Edge--GigaWorld & $2.55\;[1.98, 3.12]$ & $0.87\;[-0.11, 1.85]$ \\
\bottomrule
\end{tabular*}
\end{table}

%% file: appendix/mixed_device_results.tex
\begingroup\footnotesize
\setlength{\tabcolsep}{2pt}
\renewcommand{\arraystretch}{1.12}
\setlength{\LTleft}{0pt plus 1fill}
\setlength{\LTright}{0pt plus 1fill}
\setlength{\LTcapwidth}{\linewidth}
\setlength{\LTpre}{8pt}
\setlength{\LTpost}{8pt}
\begin{longtable}{@{}>{\raggedright\arraybackslash}p{0.105\linewidth} *{4}{>{\centering\arraybackslash}p{0.075\linewidth}} >{\centering\arraybackslash}p{0.065\linewidth} >{\centering\arraybackslash}p{0.09\linewidth} *{2}{>{\centering\arraybackslash}p{0.08\linewidth}} >{\centering\arraybackslash}p{0.09\linewidth} >{\centering\arraybackslash}p{\dimexpr0.19\linewidth-20\tabcolsep\relax}@{}}
\caption{Platform-level Evaluation results. Tasks receive equal weight within each platform; visual and progress metrics use 20 trajectories per task. Gripper IDM uses the independent subset in Appendix~\ref{app:idm_validation}. Bold marks the best mean at the displayed precision. Dashes denote Ego components reported in Table~\ref{tab:ego_idm_results}. GigaWorld was not evaluated on Ego.}\label{tab:device_evaluation}\\
\toprule
Model & MAE $\downarrow$ & MSE $\downarrow$ & \shortstack{PSNR $\uparrow$\\(dB)} & SSIM $\uparrow$ & \shortstack{Frame\\FID $\downarrow$} & \shortstack{FVD $\downarrow$\\(R3D-18)} & \shortstack{Position\\(mm) $\downarrow$} & \shortstack{Rotation\\(${}^\circ$) $\downarrow$} & \shortstack{Gripper\\(norm.) $\downarrow$} & \shortstack{Progress\\(0--100) $\uparrow$} \\
\midrule
\endfirsthead
\multicolumn{11}{@{}l}{Table~\thetable\ (continued)} \\
\toprule
Model & MAE $\downarrow$ & MSE $\downarrow$ & \shortstack{PSNR $\uparrow$\\(dB)} & SSIM $\uparrow$ & \shortstack{Frame\\FID $\downarrow$} & \shortstack{FVD $\downarrow$\\(R3D-18)} & \shortstack{Position\\(mm) $\downarrow$} & \shortstack{Rotation\\(${}^\circ$) $\downarrow$} & \shortstack{Gripper\\(norm.) $\downarrow$} & \shortstack{Progress\\(0--100) $\uparrow$} \\
\midrule
\endhead
\multicolumn{11}{r@{}}{\footnotesize Continued on next page} \\
\endfoot
\bottomrule
\endlastfoot
\multicolumn{11}{@{}l}{\textit{ALOHA}} \\*
\shortstack[l]{Cosmos\\Nano} & 0.0614 & 0.0160 & 18.08 & 0.7250 & 20.78 & 12.04 & \textbf{18.14} & \textbf{4.92} & 0.0392 & \textbf{90.89} \\*
\shortstack[l]{Cosmos\\Edge} & \textbf{0.0574} & \textbf{0.0143} & \textbf{18.59} & \textbf{0.7365} & \textbf{20.74} & \textbf{10.87} & 18.49 & 5.04 & 0.0223 & 90.38 \\*
GigaWorld & 0.0713 & 0.0184 & 17.42 & 0.7044 & 30.45 & 22.76 & 24.28 & 6.15 & \textbf{0.0207} & 84.75 \\*
\shortstack[l]{DreamDojo\\2B} & 0.0646 & 0.0173 & 17.72 & 0.7157 & 23.11 & 11.38 & 19.84 & 5.42 & 0.0228 & 90.24 \\
\midrule
\multicolumn{11}{@{}l}{\textit{Tianji}} \\*
\shortstack[l]{Cosmos\\Nano} & 0.0316 & 0.0071 & 21.66 & 0.8298 & \textbf{28.97} & 13.01 & \textbf{10.05} & \textbf{2.64} & 0.0253 & \textbf{92.04} \\*
\shortstack[l]{Cosmos\\Edge} & \textbf{0.0285} & \textbf{0.0059} & \textbf{22.47} & \textbf{0.8416} & 30.79 & 11.49 & 10.14 & 2.72 & \textbf{0.0235} & 91.06 \\*
GigaWorld & 0.0376 & 0.0080 & 21.04 & 0.8153 & 42.09 & 16.06 & 13.01 & 3.49 & 0.0246 & 89.06 \\*
\shortstack[l]{DreamDojo\\2B} & 0.0307 & 0.0064 & 22.07 & 0.8387 & 36.91 & \textbf{9.77} & 11.36 & 3.11 & 0.0279 & 91.46 \\
\midrule
\multicolumn{11}{@{}l}{\textit{Flexiv}} \\*
\shortstack[l]{Cosmos\\Nano} & 0.0664 & 0.0184 & 17.50 & 0.6882 & \textbf{19.56} & 8.06 & 16.97 & 2.72 & 0.0340 & 81.46 \\*
\shortstack[l]{Cosmos\\Edge} & \textbf{0.0615} & 0.0165 & 17.98 & 0.7035 & 20.88 & 8.48 & \textbf{16.66} & \textbf{2.67} & \textbf{0.0330} & 80.53 \\*
GigaWorld & 0.0642 & \textbf{0.0148} & \textbf{18.36} & \textbf{0.7118} & 22.85 & 10.99 & 17.45 & 2.78 & 0.0395 & 78.57 \\*
\shortstack[l]{DreamDojo\\2B} & 0.0669 & 0.0183 & 17.49 & 0.6863 & 24.45 & \textbf{7.55} & 16.86 & 2.74 & 0.0336 & \textbf{83.45} \\
\midrule
\multicolumn{11}{@{}l}{\textit{Astribot}} \\*
\shortstack[l]{Cosmos\\Nano} & 0.0732 & 0.0214 & 16.77 & 0.6228 & 19.00 & 8.36 & 17.35 & 2.84 & 0.0125 & 90.89 \\*
\shortstack[l]{Cosmos\\Edge} & \textbf{0.0581} & \textbf{0.0153} & \textbf{18.28} & \textbf{0.6628} & \textbf{18.84} & 8.08 & \textbf{14.67} & \textbf{1.91} & \textbf{0.0124} & 91.04 \\*
GigaWorld & 0.0761 & 0.0202 & 16.98 & 0.6302 & 37.27 & 15.63 & 16.27 & 2.07 & 0.0134 & 89.36 \\*
\shortstack[l]{DreamDojo\\2B} & 0.0606 & 0.0164 & 17.97 & 0.6560 & 24.51 & \textbf{7.66} & 14.93 & 2.10 & 0.0241 & \textbf{92.44} \\
\midrule
\multicolumn{11}{@{}l}{\textit{Finger}} \\*
\shortstack[l]{Cosmos\\Nano} & \textbf{0.0752} & \textbf{0.0196} & \textbf{17.20} & \textbf{0.5500} & \textbf{24.15} & \textbf{12.43} & \textbf{6.75} & \textbf{1.71} & \textbf{0.0184} & \textbf{92.52} \\*
\shortstack[l]{Cosmos\\Edge} & 0.0793 & 0.0207 & 16.99 & 0.5388 & 32.29 & 19.35 & 7.19 & 1.78 & 0.0188 & 92.22 \\*
GigaWorld & 0.0866 & 0.0234 & 16.43 & 0.5235 & 44.05 & 20.57 & 11.53 & 2.60 & 0.0291 & 88.11 \\*
\shortstack[l]{DreamDojo\\2B} & 0.0806 & 0.0218 & 16.78 & 0.5346 & 31.04 & 12.54 & 7.63 & 1.93 & 0.0219 & 92.37 \\
\midrule
\multicolumn{11}{@{}l}{\textit{Gripper}} \\*
\shortstack[l]{Cosmos\\Nano} & \textbf{0.0648} & \textbf{0.0156} & \textbf{18.36} & \textbf{0.5762} & \textbf{15.08} & \textbf{7.95} & \textbf{9.56} & \textbf{1.11} & 0.0126 & \textbf{94.27} \\*
\shortstack[l]{Cosmos\\Edge} & 0.0687 & 0.0169 & 18.01 & 0.5656 & 19.81 & 10.95 & 10.40 & 1.22 & \textbf{0.0120} & 93.55 \\*
GigaWorld & 0.0950 & 0.0268 & 15.90 & 0.4852 & 31.21 & 18.90 & 16.37 & 2.04 & 0.0171 & 91.83 \\*
\shortstack[l]{DreamDojo\\2B} & 0.0720 & 0.0183 & 17.63 & 0.5533 & 22.58 & 10.53 & 11.03 & 1.35 & 0.0126 & 93.67 \\
\midrule
\multicolumn{11}{@{}l}{\textit{UMI}} \\*
\shortstack[l]{Cosmos\\Nano} & 0.0344 & 0.0056 & 22.66 & 0.7473 & \textbf{9.25} & \textbf{5.07} & \textbf{8.15} & \textbf{1.16} & \textbf{0.0182} & 90.44 \\*
\shortstack[l]{Cosmos\\Edge} & \textbf{0.0327} & \textbf{0.0051} & \textbf{23.19} & \textbf{0.7667} & 9.56 & 5.88 & 8.41 & \textbf{1.16} & 0.0185 & 89.92 \\*
GigaWorld & 0.0509 & 0.0098 & 20.13 & 0.6390 & 20.00 & 8.58 & 13.53 & 1.84 & 0.0306 & 87.61 \\*
\shortstack[l]{DreamDojo\\2B} & 0.0391 & 0.0069 & 21.75 & 0.7126 & 15.71 & 7.25 & 9.67 & 1.26 & 0.0218 & \textbf{90.53} \\
\midrule
\multicolumn{11}{@{}l}{\textit{Sim.}} \\*
\shortstack[l]{Cosmos\\Nano} & 0.0362 & 0.0108 & 19.87 & 0.8109 & \textbf{17.72} & 10.67 & \textbf{14.70} & \textbf{4.65} & \textbf{0.0187} & 94.03 \\*
\shortstack[l]{Cosmos\\Edge} & \textbf{0.0315} & \textbf{0.0086} & \textbf{20.80} & \textbf{0.8269} & 18.39 & \textbf{9.27} & 14.86 & 4.81 & 0.0188 & \textbf{94.40} \\*
GigaWorld & 0.0452 & 0.0129 & 19.01 & 0.7760 & 31.75 & 19.46 & 18.16 & 5.60 & 0.0217 & 93.62 \\*
\shortstack[l]{DreamDojo\\2B} & 0.0346 & 0.0102 & 20.04 & 0.8152 & 18.13 & 10.32 & 15.68 & 5.24 & 0.0230 & 93.67 \\
\midrule
\multicolumn{11}{@{}l}{\textit{Ego}} \\*
\shortstack[l]{Cosmos\\Nano} & \textbf{0.0430} & \textbf{0.0100} & \textbf{20.13} & \textbf{0.7533} & \textbf{20.72} & \textbf{10.54} & -- & -- & -- & \textbf{90.39} \\*
\shortstack[l]{Cosmos\\Edge} & 0.0448 & 0.0101 & 20.07 & 0.7528 & 30.75 & 21.75 & -- & -- & -- & 89.67 \\*
\shortstack[l]{DreamDojo\\2B} & 0.0452 & 0.0107 & 19.91 & 0.7413 & 23.02 & 10.58 & -- & -- & -- & 89.37 \\
\end{longtable}
\endgroup

\begingroup\footnotesize
\setlength{\tabcolsep}{2pt}
\renewcommand{\arraystretch}{1.12}
\setlength{\LTleft}{0pt plus 1fill}
\setlength{\LTright}{0pt plus 1fill}
\setlength{\LTcapwidth}{\linewidth}
\setlength{\LTpre}{8pt}
\setlength{\LTpost}{8pt}
\begin{longtable}{@{}>{\raggedright\arraybackslash}p{0.105\linewidth} *{4}{>{\centering\arraybackslash}p{0.075\linewidth}} >{\centering\arraybackslash}p{0.065\linewidth} >{\centering\arraybackslash}p{0.09\linewidth} *{2}{>{\centering\arraybackslash}p{0.08\linewidth}} >{\centering\arraybackslash}p{0.09\linewidth} >{\centering\arraybackslash}p{\dimexpr0.19\linewidth-20\tabcolsep\relax}@{}}
\caption{Platform-level Long rollout results. Tasks receive equal weight within each platform; each contributes 5 trajectories. Bold marks the best mean at the displayed precision. Dashes denote Ego components reported in Table~\ref{tab:ego_idm_results}. GigaWorld was not evaluated on Ego.}\label{tab:device_long_rollout}\\
\toprule
Model & MAE $\downarrow$ & MSE $\downarrow$ & \shortstack{PSNR $\uparrow$\\(dB)} & SSIM $\uparrow$ & \shortstack{Frame\\FID $\downarrow$} & \shortstack{FVD $\downarrow$\\(R3D-18)} & \shortstack{Position\\(mm) $\downarrow$} & \shortstack{Rotation\\(${}^\circ$) $\downarrow$} & \shortstack{Gripper\\(norm.) $\downarrow$} & \shortstack{Progress\\(0--100) $\uparrow$} \\
\midrule
\endfirsthead
\multicolumn{11}{@{}l}{Table~\thetable\ (continued)} \\
\toprule
Model & MAE $\downarrow$ & MSE $\downarrow$ & \shortstack{PSNR $\uparrow$\\(dB)} & SSIM $\uparrow$ & \shortstack{Frame\\FID $\downarrow$} & \shortstack{FVD $\downarrow$\\(R3D-18)} & \shortstack{Position\\(mm) $\downarrow$} & \shortstack{Rotation\\(${}^\circ$) $\downarrow$} & \shortstack{Gripper\\(norm.) $\downarrow$} & \shortstack{Progress\\(0--100) $\uparrow$} \\
\midrule
\endhead
\multicolumn{11}{r@{}}{\footnotesize Continued on next page} \\
\endfoot
\bottomrule
\endlastfoot
\multicolumn{11}{@{}l}{\textit{ALOHA}} \\*
\shortstack[l]{Cosmos\\Nano} & 0.0687 & 0.0180 & 17.48 & 0.6997 & 29.47 & 20.03 & 20.10 & \textbf{4.89} & 0.0382 & 88.24 \\*
\shortstack[l]{Cosmos\\Edge} & \textbf{0.0637} & \textbf{0.0162} & \textbf{17.97} & \textbf{0.7113} & 32.88 & 17.10 & \textbf{19.62} & 4.91 & 0.0248 & 88.18 \\*
GigaWorld & 0.0765 & 0.0199 & 17.03 & 0.6845 & 40.27 & 28.05 & 23.82 & 5.94 & \textbf{0.0203} & 85.20 \\*
\shortstack[l]{DreamDojo\\2B} & 0.0669 & 0.0176 & 17.56 & 0.7035 & \textbf{27.01} & \textbf{14.86} & 20.22 & 5.16 & 0.0249 & \textbf{91.13} \\
\midrule
\multicolumn{11}{@{}l}{\textit{Tianji}} \\*
\shortstack[l]{Cosmos\\Nano} & 0.0514 & 0.0133 & 18.92 & 0.7401 & \textbf{51.46} & 23.51 & 13.67 & \textbf{3.33} & 0.0289 & \textbf{88.92} \\*
\shortstack[l]{Cosmos\\Edge} & 0.0477 & 0.0119 & 19.56 & 0.7498 & 52.03 & 21.83 & \textbf{13.50} & 3.41 & \textbf{0.0285} & 86.19 \\*
GigaWorld & 0.0545 & 0.0130 & 18.94 & 0.7442 & 63.05 & 24.69 & 16.66 & 4.22 & 0.0325 & 86.45 \\*
\shortstack[l]{DreamDojo\\2B} & \textbf{0.0472} & \textbf{0.0114} & \textbf{19.65} & \textbf{0.7572} & 55.15 & \textbf{18.12} & 14.94 & 3.93 & 0.0350 & 88.45 \\
\midrule
\multicolumn{11}{@{}l}{\textit{Flexiv}} \\*
\shortstack[l]{Cosmos\\Nano} & 0.0939 & 0.0291 & 15.41 & 0.6172 & 39.87 & 17.37 & 19.75 & 2.97 & 0.0630 & 69.91 \\*
\shortstack[l]{Cosmos\\Edge} & 0.0865 & 0.0263 & 15.91 & 0.6376 & 38.60 & 18.16 & 18.77 & 2.94 & 0.0646 & 71.94 \\*
GigaWorld & \textbf{0.0829} & \textbf{0.0208} & \textbf{16.92} & \textbf{0.6600} & \textbf{35.92} & 20.03 & 18.09 & 2.87 & \textbf{0.0575} & \textbf{73.25} \\*
\shortstack[l]{DreamDojo\\2B} & 0.0855 & 0.0256 & 16.00 & 0.6334 & 38.81 & \textbf{16.02} & \textbf{17.78} & \textbf{2.78} & 0.0578 & 72.10 \\
\midrule
\multicolumn{11}{@{}l}{\textit{Astribot}} \\*
\shortstack[l]{Cosmos\\Nano} & 0.0902 & 0.0280 & 15.63 & 0.5807 & \textbf{33.14} & 21.73 & 19.84 & 3.55 & \textbf{0.0216} & 86.16 \\*
\shortstack[l]{Cosmos\\Edge} & 0.0785 & 0.0229 & 16.57 & 0.6032 & 34.27 & 19.61 & \textbf{15.24} & \textbf{2.17} & 0.0243 & 86.71 \\*
GigaWorld & 0.0891 & 0.0249 & 16.06 & 0.5941 & 48.27 & 26.79 & 16.35 & 2.29 & 0.0219 & 86.07 \\*
\shortstack[l]{DreamDojo\\2B} & \textbf{0.0730} & \textbf{0.0206} & \textbf{16.95} & \textbf{0.6180} & 34.32 & \textbf{14.38} & 15.52 & 2.36 & 0.0369 & \textbf{90.60} \\
\midrule
\multicolumn{11}{@{}l}{\textit{Finger}} \\*
\shortstack[l]{Cosmos\\Nano} & \textbf{0.1151} & \textbf{0.0360} & \textbf{14.54} & \textbf{0.4314} & \textbf{50.76} & \textbf{31.33} & \textbf{12.94} & \textbf{3.39} & 0.0417 & \textbf{89.76} \\*
\shortstack[l]{Cosmos\\Edge} & 0.1247 & 0.0397 & 14.12 & 0.4084 & 66.84 & 47.46 & 13.27 & 3.52 & \textbf{0.0407} & 84.69 \\*
GigaWorld & 0.1380 & 0.0452 & 13.51 & 0.3975 & 80.76 & 56.08 & 18.76 & 4.23 & 0.0493 & 83.06 \\*
\shortstack[l]{DreamDojo\\2B} & 0.1225 & 0.0387 & 14.23 & 0.4200 & 63.52 & 35.13 & 14.05 & 3.73 & 0.0481 & 83.79 \\
\midrule
\multicolumn{11}{@{}l}{\textit{Gripper}} \\*
\shortstack[l]{Cosmos\\Nano} & \textbf{0.1002} & \textbf{0.0295} & \textbf{15.60} & \textbf{0.4545} & \textbf{25.73} & \textbf{17.57} & \textbf{15.86} & \textbf{1.76} & 0.0262 & 87.60 \\*
\shortstack[l]{Cosmos\\Edge} & 0.1059 & 0.0319 & 15.19 & 0.4460 & 31.05 & 22.74 & 17.12 & 1.89 & \textbf{0.0227} & 88.69 \\*
GigaWorld & 0.1270 & 0.0409 & 14.11 & 0.3895 & 41.58 & 29.54 & 23.62 & 2.87 & 0.0278 & 88.55 \\*
\shortstack[l]{DreamDojo\\2B} & 0.1090 & 0.0332 & 14.98 & 0.4399 & 32.10 & 20.33 & 16.94 & 2.00 & \textbf{0.0227} & \textbf{89.28} \\
\midrule
\multicolumn{11}{@{}l}{\textit{UMI}} \\*
\shortstack[l]{Cosmos\\Nano} & 0.0568 & 0.0122 & 19.17 & 0.5923 & \textbf{19.64} & \textbf{9.60} & 12.44 & 1.75 & 0.0285 & \textbf{85.82} \\*
\shortstack[l]{Cosmos\\Edge} & 0.0572 & 0.0121 & 19.19 & 0.6008 & 20.11 & 10.44 & \textbf{12.39} & \textbf{1.73} & \textbf{0.0260} & 84.77 \\*
GigaWorld & 0.0772 & 0.0181 & 17.52 & 0.5208 & 36.92 & 15.54 & 17.35 & 2.41 & 0.0440 & 83.07 \\*
\shortstack[l]{DreamDojo\\2B} & \textbf{0.0549} & \textbf{0.0115} & \textbf{19.47} & \textbf{0.6158} & 23.84 & 11.16 & 13.43 & 1.93 & 0.0306 & 84.37 \\
\midrule
\multicolumn{11}{@{}l}{\textit{Sim.}} \\*
\shortstack[l]{Cosmos\\Nano} & 0.0506 & 0.0170 & 17.90 & 0.7768 & 39.74 & 29.04 & \textbf{20.96} & \textbf{7.07} & 0.0516 & 84.44 \\*
\shortstack[l]{Cosmos\\Edge} & \textbf{0.0444} & \textbf{0.0141} & \textbf{18.71} & \textbf{0.7917} & 36.81 & \textbf{25.48} & 20.99 & 7.47 & 0.0413 & 85.77 \\*
GigaWorld & 0.0549 & 0.0175 & 17.73 & 0.7524 & 44.81 & 31.27 & 23.34 & 7.94 & \textbf{0.0372} & \textbf{91.62} \\*
\shortstack[l]{DreamDojo\\2B} & 0.0448 & 0.0145 & 18.58 & 0.7891 & \textbf{34.71} & 26.60 & 21.81 & 7.79 & 0.0508 & 85.24 \\
\midrule
\multicolumn{11}{@{}l}{\textit{Ego}} \\*
\shortstack[l]{Cosmos\\Nano} & \textbf{0.0604} & \textbf{0.0149} & \textbf{18.44} & \textbf{0.6905} & \textbf{41.45} & \textbf{20.64} & -- & -- & -- & \textbf{88.58} \\*
\shortstack[l]{Cosmos\\Edge} & 0.0686 & 0.0172 & 17.83 & 0.6717 & 57.14 & 37.39 & -- & -- & -- & 87.12 \\*
\shortstack[l]{DreamDojo\\2B} & 0.0628 & 0.0157 & 18.26 & 0.6876 & 42.30 & 21.17 & -- & -- & -- & 83.99 \\
\end{longtable}
\endgroup

%% file: appendix/ego_idm_results.tex
\begingroup\small
\setlength{\tabcolsep}{3pt}
\renewcommand{\arraystretch}{1.12}
\setlength{\LTleft}{0pt plus 1fill}
\setlength{\LTright}{0pt plus 1fill}
\setlength{\LTcapwidth}{\linewidth}
\setlength{\LTpre}{8pt}
\setlength{\LTpost}{8pt}
\begin{longtable}{@{}l*{6}{r}@{}}
\caption{Ego motion discrepancies with equal task weights. Camera, wrist, and fingertip components are reported separately. All entries are errors, with lower values indicating greater agreement.}\label{tab:ego_idm_results}\\
\toprule
& \multicolumn{3}{c}{Evaluation} & \multicolumn{3}{c}{Long rollout} \\
\cmidrule(lr){2-4}\cmidrule(l){5-7}
Component & \shortstack{Cosmos\\Nano} & \shortstack{Cosmos\\Edge} & \shortstack{DreamDojo\\2B} & \shortstack{Cosmos\\Nano} & \shortstack{Cosmos\\Edge} & \shortstack{DreamDojo\\2B} \\
\midrule
\endfirsthead
\multicolumn{7}{@{}l}{Table~\thetable\ (continued)} \\
\toprule
& \multicolumn{3}{c}{Evaluation} & \multicolumn{3}{c}{Long rollout} \\
\cmidrule(lr){2-4}\cmidrule(l){5-7}
Component & \shortstack{Cosmos\\Nano} & \shortstack{Cosmos\\Edge} & \shortstack{DreamDojo\\2B} & \shortstack{Cosmos\\Nano} & \shortstack{Cosmos\\Edge} & \shortstack{DreamDojo\\2B} \\
\midrule
\endhead
\multicolumn{7}{r@{}}{\footnotesize Continued on next page} \\
\endfoot
\bottomrule
\endlastfoot
Camera position (mm) & \textbf{30.92} & 34.53 & 34.01 & \textbf{33.66} & 36.81 & 37.16 \\
Camera rotation (${}^\circ$) & \textbf{2.00} & 2.17 & 2.25 & \textbf{2.20} & 2.33 & 2.39 \\
Left wrist position (mm) & \textbf{40.96} & 46.80 & 47.19 & \textbf{40.87} & 46.33 & 46.96 \\
Left wrist rotation (${}^\circ$) & \textbf{8.21} & 9.27 & 9.90 & \textbf{6.37} & 7.46 & 7.66 \\
Left fingertip (mm) & \textbf{10.42} & 12.54 & 13.06 & \textbf{11.36} & 13.24 & 15.46 \\
Right wrist position (mm) & \textbf{43.34} & 48.72 & 49.09 & \textbf{43.04} & 48.06 & 48.92 \\
Right wrist rotation (${}^\circ$) & \textbf{7.96} & 9.23 & 9.89 & \textbf{7.79} & 8.54 & 8.97 \\
Right fingertip (mm) & \textbf{9.20} & 10.85 & 10.95 & \textbf{9.48} & 10.63 & 11.58 \\
\end{longtable}
\endgroup

%% file: appendix/long_horizon_full_results.tex
\subsection{Long-horizon stability results}
\label{app:long_horizon_results}
Table~\ref{tab:long_horizon_full_results} reports all trajectory-level stability components for four models on the shared task set. Table~\ref{tab:platform_stability} gives the corresponding platform summaries. Stage scores retain their original units; all degradation values use the sign convention in Equation~\ref{eq:temporal_degradation}.
\begingroup\footnotesize
\setlength{\tabcolsep}{3pt}
\renewcommand{\arraystretch}{1.12}
\setlength{\LTleft}{0pt plus 1fill}
\setlength{\LTright}{0pt plus 1fill}
\setlength{\LTcapwidth}{\linewidth}
\begin{longtable}{@{}>{\raggedright\arraybackslash}p{0.20\linewidth} >{\raggedright\arraybackslash}p{0.13\linewidth} *{3}{>{\raggedleft\arraybackslash}p{0.08\linewidth}} >{\centering\arraybackslash}p{\dimexpr0.43\linewidth-10\tabcolsep\relax}@{}}
\caption{Three-stage Long rollout results. $D_m$ is signed degradation with its paired trajectory-bootstrap 95\% interval.}\label{tab:long_horizon_full_results}\\
\toprule
Metric & Model & Early & Middle & Late & $D_m$ [95\% CI] \\
\midrule
\endfirsthead
\multicolumn{6}{@{}l}{Table~\thetable\ (continued)} \\
\toprule
Metric & Model & Early & Middle & Late & $D_m$ [95\% CI] \\
\midrule
\endhead
\midrule
\multicolumn{6}{r@{}}{\footnotesize Continued on next page} \\
\endfoot
\bottomrule
\endlastfoot
MAE & Cosmos Nano & 0.0698 & 0.1004 & 0.1088 & $+0.0390\;[0.0366,0.0414]$ \\*
 & Cosmos Edge & 0.0700 & 0.1027 & 0.1124 & $+0.0424\;[0.0404,0.0446]$ \\*
 & GigaWorld & 0.0857 & 0.1190 & 0.1271 & $+0.0414\;[0.0390,0.0437]$ \\*
 & DreamDojo-2B & 0.0716 & 0.1030 & 0.1111 & $+0.0395\;[0.0371,0.0421]$ \\
\addlinespace[3pt]
MSE & Cosmos Nano & 0.0191 & 0.0308 & 0.0344 & $+0.0153\;[0.0140,0.0165]$ \\*
 & Cosmos Edge & 0.0190 & 0.0318 & 0.0358 & $+0.0168\;[0.0157,0.0180]$ \\*
 & GigaWorld & 0.0244 & 0.0378 & 0.0421 & $+0.0178\;[0.0166,0.0189]$ \\*
 & DreamDojo-2B & 0.0198 & 0.0319 & 0.0354 & $+0.0157\;[0.0144,0.0170]$ \\
\addlinespace[3pt]
PSNR (dB) & Cosmos Nano & 17.76 & 15.62 & 15.09 & $+2.66\;[2.49,2.83]$ \\*
 & Cosmos Edge & 17.89 & 15.60 & 15.01 & $+2.89\;[2.74,3.03]$ \\*
 & GigaWorld & 16.67 & 14.81 & 14.41 & $+2.25\;[2.14,2.37]$ \\*
 & DreamDojo-2B & 17.69 & 15.58 & 15.05 & $+2.64\;[2.49,2.80]$ \\
\addlinespace[3pt]
SSIM & Cosmos Nano & 0.6089 & 0.5038 & 0.4873 & $+0.1217\;[0.1159,0.1277]$ \\*
 & Cosmos Edge & 0.6104 & 0.5002 & 0.4818 & $+0.1287\;[0.1232,0.1340]$ \\*
 & GigaWorld & 0.5623 & 0.4707 & 0.4598 & $+0.1024\;[0.0939,0.1105]$ \\*
 & DreamDojo-2B & 0.6037 & 0.5042 & 0.4891 & $+0.1146\;[0.1096,0.1197]$ \\
\addlinespace[3pt]
Position (mm) & Cosmos Nano & 12.51 & 18.75 & 19.31 & $+6.80\;[5.64,8.09]$ \\*
 & Cosmos Edge & 12.64 & 19.02 & 19.79 & $+7.15\;[5.67,8.91]$ \\*
 & GigaWorld & 17.06 & 24.31 & 25.16 & $+8.09\;[7.19,8.96]$ \\*
 & DreamDojo-2B & 13.22 & 19.00 & 19.19 & $+5.97\;[5.14,6.88]$ \\
\addlinespace[3pt]
Rotation (${}^\circ$) & Cosmos Nano & 2.38 & 3.36 & 3.38 & $+0.99\;[0.83,1.16]$ \\*
 & Cosmos Edge & 2.42 & 3.41 & 3.39 & $+0.97\;[0.78,1.15]$ \\*
 & GigaWorld & 3.10 & 4.32 & 4.28 & $+1.18\;[1.01,1.35]$ \\*
 & DreamDojo-2B & 2.61 & 3.55 & 3.57 & $+0.96\;[0.79,1.13]$ \\
\addlinespace[3pt]
Gripper (norm.) & Cosmos Nano & 0.0254 & 0.0367 & 0.0407 & $+0.0153\;[0.0117,0.0191]$ \\*
 & Cosmos Edge & 0.0215 & 0.0338 & 0.0388 & $+0.0173\;[0.0136,0.0210]$ \\*
 & GigaWorld & 0.0272 & 0.0400 & 0.0421 & $+0.0149\;[0.0117,0.0181]$ \\*
 & DreamDojo-2B & 0.0237 & 0.0376 & 0.0409 & $+0.0172\;[0.0123,0.0226]$ \\
\addlinespace[3pt]
Progress (points) & Cosmos Nano & 92.33 & 87.66 & 82.06 & $+10.26\;[8.51,12.10]$ \\*
 & Cosmos Edge & 91.81 & 86.49 & 82.23 & $+9.58\;[7.76,11.35]$ \\*
 & GigaWorld & 89.86 & 84.65 & 83.42 & $+6.44\;[5.12,7.75]$ \\*
 & DreamDojo-2B & 92.73 & 86.51 & 82.57 & $+10.16\;[8.34,12.06]$ \\
\end{longtable}
\endgroup

\begingroup\footnotesize
\setlength{\tabcolsep}{3pt}
\renewcommand{\arraystretch}{1.12}
\setlength{\LTleft}{0pt plus 1fill}
\setlength{\LTright}{0pt plus 1fill}
\setlength{\LTcapwidth}{\linewidth}
\begin{longtable}{@{}>{\raggedright\arraybackslash}p{0.14\linewidth} >{\raggedright\arraybackslash}p{0.13\linewidth} *{3}{>{\centering\arraybackslash}p{\dimexpr(0.73\linewidth-8\tabcolsep)/3\relax}}@{}}
\caption{Temporal degradation by collection platform. Tasks receive equal weight within each platform. Positive values indicate deterioration.}\label{tab:platform_stability}\\
\toprule
Platform & Model & PSNR drop (dB) & Position increase (mm) & Progress drop (points) \\
\midrule
\endfirsthead
\multicolumn{5}{@{}l}{Table~\thetable\ (continued)} \\
\toprule
Platform & Model & PSNR drop (dB) & Position increase (mm) & Progress drop (points) \\
\midrule
\endhead
\midrule
\multicolumn{5}{r@{}}{\footnotesize Continued on next page} \\
\endfoot
\bottomrule
\endlastfoot
ALOHA & Cosmos Nano & +0.36 & +0.53 & +5.70 \\*
 & Cosmos Edge & +0.92 & +0.54 & +3.12 \\*
 & GigaWorld & +0.29 & -1.30 & +2.60 \\*
 & DreamDojo-2B & +0.11 & +2.63 & +7.46 \\
\addlinespace[3pt]
Tianji & Cosmos Nano & +3.02 & +5.21 & +7.33 \\*
 & Cosmos Edge & +2.91 & +4.47 & +10.11 \\*
 & GigaWorld & +2.48 & +4.97 & +2.64 \\*
 & DreamDojo-2B & +2.88 & +4.48 & +8.43 \\
\addlinespace[3pt]
Flexiv & Cosmos Nano & +2.48 & +0.78 & +20.73 \\*
 & Cosmos Edge & +2.60 & +0.25 & +20.29 \\*
 & GigaWorld & +1.55 & -1.34 & +12.45 \\*
 & DreamDojo-2B & +2.15 & -1.83 & +8.88 \\
\addlinespace[3pt]
Astribot & Cosmos Nano & +0.43 & -0.48 & +9.20 \\*
 & Cosmos Edge & +1.28 & +0.15 & +7.16 \\*
 & GigaWorld & +1.15 & +0.12 & +5.86 \\*
 & DreamDojo-2B & +1.37 & +1.18 & +7.73 \\
\addlinespace[3pt]
Finger & Cosmos Nano & +2.43 & +6.47 & +6.31 \\*
 & Cosmos Edge & +3.04 & +7.54 & +13.06 \\*
 & GigaWorld & +2.88 & +8.35 & +8.75 \\*
 & DreamDojo-2B & +2.57 & +6.94 & +17.56 \\
\addlinespace[3pt]
Gripper & Cosmos Nano & +3.22 & +8.28 & +14.16 \\*
 & Cosmos Edge & +3.11 & +8.91 & +10.81 \\*
 & GigaWorld & +2.12 & +9.13 & +8.72 \\*
 & DreamDojo-2B & +2.99 & +7.13 & +9.89 \\
\addlinespace[3pt]
UMI & Cosmos Nano & +3.44 & +5.65 & +6.63 \\*
 & Cosmos Edge & +4.03 & +4.51 & +3.36 \\*
 & GigaWorld & +1.62 & +3.10 & +3.68 \\*
 & DreamDojo-2B & +3.76 & +6.71 & +7.80 \\
\addlinespace[3pt]
Simulation & Cosmos Nano & +3.31 & +7.86 & +15.36 \\*
 & Cosmos Edge & +3.61 & +7.03 & +11.05 \\*
 & GigaWorld & +3.36 & +5.54 & +6.02 \\*
 & DreamDojo-2B & +3.30 & +6.04 & +15.40 \\
\end{longtable}
\endgroup

The Cosmos Nano--Cosmos Edge difference in position degradation is $-0.35$\,mm (95\% interval $[-1.07,0.30]$), and their progress-drop difference is $0.69$ points ($[-1.36,2.81]$). Both intervals span zero. GigaWorld has a smaller mean progress decline than both Cosmos models, alongside the highest position errors in all three stages. DreamDojo-2B has the smallest mean position-error increase. Its progress consistency declines by a similar amount to Cosmos Nano.

%% file: appendix/appendix_policy.tex
\section{Policy Evaluation and Real-Robot Transfer}
\label{app:policy_details}

Sections~\ref{sec:policy_estimation} and~\ref{sec:rl_transfer} report fixed-policy success-rate estimation and real-robot transfer after DSRL in Task-centered and Play-trained simulators. This appendix describes the closed-loop protocol, success criteria, and RL formulation and training settings used in these experiments.

\subsection{Policy success-rate estimation}
\label{app:policy_estimation}

\paragraph{Simulator training data.}
The Task-centered simulator is trained on task-centered data collected separately for comparison. Ours uses RoboWorld100 training data collected through task-relevant play. The two conditions therefore compare data-collection protocols.

\paragraph{Closed-loop trials.}
For each task in Table~\ref{tab:policy_success_estimation}, we evaluate the same fixed policy in both learned simulators and on the real robot. Trials share the task objective, policy checkpoint, observation/action interface, control frequency, and time limit, with matched initial-condition distributions. Subsequent actions are produced from each environment's own observations. Test initializations and source episodes are kept separate from policy training, world-model training, and evaluator selection.

\paragraph{Conditioning and state updates.}
The Tianji closed-loop experiments condition the world model on policy-generated absolute joint-position and gripper targets, using the same action adaptation and normalization as in training. We initialize each rollout with a real image and proprioceptive state. After each action chunk, its final generated observation is fed back to the policy, and the next proprioceptive input is set to the chunk's final joint-position and gripper targets. This target-tracking approximation neglects controller latency and tracking error. The world model predicts object changes and task progression, which influence subsequent policy decisions through the generated observations.

\paragraph{Completion labels and success rates.}
All success and failure labels in Tables~\ref{tab:policy_success_estimation} and~\ref{tab:rl_transfer} are assigned manually. Human evaluators assess generated videos and real-robot executions using the same task-specific completion criterion across environments and policy variants. For environment $E$, success rate $\hat s_E$ is the number of successful trials divided by the total number of trials. Table~\ref{tab:policy_success_estimation} reports ten trials per task and environment for the real robot and the two learned simulators. For simulator $M$, signed bias is $100(\hat s_M-\hat s_{\mathrm{real}})$ and absolute error is its magnitude, both in percentage points. Errors are computed for each task--policy pair before averaging, so overestimation and underestimation cannot cancel in the absolute-error summary. The reported comparison uses one policy per task and equal task weights.

\paragraph{Scope of the comparison.}
The reported success counts and rate gaps are point estimates based on ten trials per task and environment. They assess success-rate estimation for the tested policies. Within-task policy-ranking correlations require a separate comparison of multiple policy checkpoints.

\subsection{In-model reinforcement learning and transfer}
\label{app:rl_transfer}

\paragraph{Matched simulator comparison.}
For each task in Table~\ref{tab:rl_transfer}, both simulator conditions use the same base policy, DSRL settings, world-model training budget, and simulated interaction budget. The Task-centered simulator uses data collected separately through task-oriented execution, and the Play simulator uses RoboWorld100 training data. Each resulting policy receives 20 real-robot trials using the same task-completion criterion. The reported means weight tasks equally. Play-trained simulators yield 63.3\% mean success, compared with 33.3\% for Task-centered simulators and 26.7\% for the base policies.

\subsubsection{Formulations}

In Table~\ref{tab:rl_formulations}, $x_t$ denotes the input to the noise policy, $o_t$ the visual observation, $s_t$ the state feedback, $h_t$ the visual history, and $\ell$ the task instruction. The frozen action generator $G_{\theta_0}$ repeats a single noise vector over a horizon $H$ and executes the first $K$ actions. The joint index set $\mathcal{J}$ excludes grippers. The control interval is $\delta$; $\Delta_j$, $s_j^v$, and $s_j^a$ are task-specific command limits and motion scales. Command and velocity history are retained across action chunks. The replay buffer is $\mathcal{D}$, $\mathcal{I}$ is a randomly sampled subset of target critics, and $\operatorname{sg}$ denotes stop-gradient. The terminal flag $d_t$ excludes time-limit truncation.

\input{appendix/appendix_rl_formulations}

\subsubsection{Training Settings}

\input{appendix/appendix_rl_settings}
\FloatBarrier

%% file: appendix/appendix_rl_formulations.tex
\begingroup
\small
\setlength{\tabcolsep}{5pt}
\setlength{\LTcapwidth}{\linewidth}
\renewcommand{\arraystretch}{1.25}
\begin{longtable}{@{}>{\raggedright\arraybackslash}p{0.24\linewidth}p{\dimexpr0.76\linewidth-2\tabcolsep\relax}@{}}
\caption{Formulations for latent-noise optimization and reward computation.}
\label{tab:rl_formulations}\\
\toprule
Component & Formulation \\
\midrule
\endfirsthead
\multicolumn{2}{l}{\textit{Table~\ref{tab:rl_formulations} continued}}\\
\toprule
Component & Formulation \\
\midrule
\endhead
\bottomrule
\endfoot
Latent-noise policy & $\displaystyle u_t\sim\mathcal{N}(\mu_\phi(x_t),\operatorname{diag}\sigma_\phi^2(x_t)),\quad z_t=b\tanh u_t$ \\[7pt]
Action generation & $\displaystyle A_t^{\mathrm{raw}}=[G_{\theta_0}(o_t,s_t,\ell;\mathbf{1}_H z_t^\top)]_{1:K}$ \\[7pt]
Gaussian KL & $\displaystyle \begin{aligned}[t]
\mathcal{L}_{\mathrm{KL}}(x)
&=\frac12\sum_{i=1}^{d_z}\Biggl[
\frac{\sigma_{\phi,i}^2+(\mu_{\phi,i}-\mu_{\mathrm{ref},i})^2}{\sigma_{\mathrm{ref},i}^2}-1\\
&\qquad\qquad+2\log\frac{\sigma_{\mathrm{ref},i}}{\sigma_{\phi,i}}\Biggr]
\end{aligned}$ \\[7pt]
Progress reward & $\displaystyle r_t^{\mathrm{progress}}=R_{\psi_0}^{\mathrm{progress}}(h_{t+1},\ell)$ \\[7pt]
Dynamics penalty & $\displaystyle r_t^{\mathrm{dynamics}}=-\lambda_c C_t^c-\lambda_v C_t^v-\lambda_a C_t^a$ \\[7pt]
Command projection & $\displaystyle \begin{aligned}[t]
a_{t,k,j}=\operatorname{clip}\bigl(&a_{t,k,j}^{\mathrm{raw}},\\
&\max\{l_j,a_{t,k-1,j}-\Delta_j\},\\
&\min\{u_j,a_{t,k-1,j}+\Delta_j\}\bigr)
\end{aligned}$ \\[7pt]
Projection correction cost & $\displaystyle C_t^c=\frac{1}{K\lvert\mathcal{J}\rvert}\sum_{k=1}^{K}\sum_{j\in\mathcal{J}}\left(\frac{a_{t,k,j}^{\mathrm{raw}}-a_{t,k,j}}{\Delta_j}\right)^2$ \\[7pt]
Command velocity and acceleration & $\displaystyle v_{t,k,j}=\frac{a_{t,k,j}-a_{t,k-1,j}}{\delta},\quad \dot v_{t,k,j}=\frac{v_{t,k,j}-v_{t,k-1,j}}{\delta}$ \\[7pt]
Normalized motion & $\displaystyle \tilde v_{t,k,j}=v_{t,k,j}/s_j^v,\quad\tilde a_{t,k,j}=\dot v_{t,k,j}/s_j^a$ \\[7pt]
Squared excess & $\displaystyle E(x)=(\max\{\lvert x\rvert-1,0\})^2$ \\[7pt]
Huber penalty & $\displaystyle H_1(x)=\frac12\min(\lvert x\rvert,1)^2+\max(\lvert x\rvert-1,0)$ \\[7pt]
Velocity cost & $\displaystyle C_t^v=\sum_{k=1}^{K}\sum_{j\in\mathcal{J}}[\tilde v_{t,k,j}^{\,2}+E(\tilde v_{t,k,j})]$ \\[7pt]
Acceleration cost & $\displaystyle C_t^a=\sum_{k=1}^{K}\sum_{j\in\mathcal{J}}[H_1(\tilde a_{t,k,j})+E(\tilde a_{t,k,j})]$ \\[7pt]
Critic target & $\displaystyle \begin{aligned}[t]
y_t&=r_t+\gamma^K(1-d_t)\frac{1}{\lvert\mathcal{I}\rvert}
\sum_{j\in\mathcal{I}}Q_{\bar\omega_j}(x_{t+1},z_{t+1}),\\
z_{t+1}&\sim\pi_\phi(\cdot\mid x_{t+1})
\end{aligned}$ \\[7pt]
Critic loss & $\displaystyle \mathcal{L}_Q=\mathbb{E}_{\mathcal{D}}\left[\frac{1}{N_Q}\sum_{j=1}^{N_Q}(Q_{\omega_j}(x_t,z_t)-\operatorname{sg}(y_t))^2\right]$ \\[7pt]
Temperature loss & $\displaystyle \begin{aligned}[t]
\mathcal{L}_\alpha(\xi)
&=-\mathbb{E}_{x\sim\mathcal{D},\,z\sim\pi_\phi(\cdot\mid x)}\\
&\quad\bigl[\xi\operatorname{sg}(\log\pi_\phi(z\mid x)+\mathcal{H}_{\mathrm{tar}})\bigr],
\qquad\xi=\log\alpha
\end{aligned}$ \\[7pt]
Target-critic update & $\displaystyle \bar\omega_j\leftarrow(1-\tau)\bar\omega_j+\tau\omega_j$ \\[7pt]
\end{longtable}
\endgroup

%% file: appendix/appendix_rl_settings.tex
\begin{table}[H]
\centering
\caption{Shared training settings across the three tasks. Decimal hyperparameters are reported to three decimal places.}
\label{tab:rl_training_settings}
\begingroup
\small
\renewcommand{\arraystretch}{1.15}
\begin{tabularx}{\linewidth}{@{}>{\raggedright\arraybackslash}Xl@{}}
\toprule
Setting & Value \\
\midrule
Noise dimension $d_z$ & 32 \\
Noise bound $b$ & 1 \\
Action generation horizon $H$ & 50 \\
Executed action length $K$ & 5 \\
Actor hidden dimensions & [512, 512] \\
Critic hidden dimensions & [768, 512, 256] \\
Initial mean-head gain & 0.010 \\
Initial pre-tanh standard deviation & 0.100 \\
KL coefficient $\beta$ & 0.010 \\
Number of critics $N_Q$ & 5 \\
Target-critic subset size & 2 \\
Target entropy $\mathcal{H}_{\mathrm{tar}}$ & $-16$ \\
Actor / critic learning rate & $10^{-5}$ / $10^{-5}$ \\
Temperature learning rate & $3\times10^{-4}$ \\
Actor / critic weight decay & $10^{-6}$ / $10^{-6}$ \\
Batch size & 128 \\
discount $\gamma$ & 0.990 \\
Critic updates per actor update & 1 \\
UTD & 1 \\
Target smoothing coefficient $\tau$ & 0.005 \\
Warmup steps & 25,000 \\
Max training steps & 500,000 \\
Max episode steps & 240 \\
Progress-reward weight & 1 \\
Correction coefficient $\lambda_c$ & 0.010 \\
Velocity-cost coefficient $\lambda_v$ & $1.974\times10^{-3}$ \\
Acceleration-cost coefficient $\lambda_a$ & $4.798\times10^{-3}$ \\
\bottomrule
\end{tabularx}
\endgroup
\end{table}